# Aphasia-informed lesions and relearning in large language models

## Authors

Qimiao Gao (first), Division of Artificial Intelligence and the Humanities, The Hong Kong Polytechnic University, Hong Kong.
Department of Computer Science, City University of Hong Kong, Hong Kong.
qimiaogao.work@gmail.com

Zhiyu Fan (co-first), State Key Laboratory of Cognitive Neuroscience and Learning & IDG/McGovern Institute for Brain Research, Beijing Normal University, Beijing, China.
zhiyufan@mail.bnu.edu.cn

Zaizhu Han (co-corresponding), Faculty of Psychology, Beijing Normal University, Beijing, China.
zzhhan@bnu.edu.cn

Yanchao Bi (co-corresponding), School of Psychological and Cognitive Science and Beijing Key Laboratory of Behavior and Mental Health, Peking University, Beijing, China.
IDG/McGovern Institute for Brain Research, Peking University, Beijing, China.
Institute for Artificial Intelligence, Peking University, Beijing, China.
Chinese Institute for Brain Research, Beijing, China.
ybi@pku.edu.cn

Jixing Li (corresponding), Division of Artificial Intelligence and the Humanities, The Hong Kong Polytechnic University, Hong Kong.
jixing.us@gmail.com

## Acknowledgements

This project is supported by the National Natural Science Foundation of China (NSFC; 32500999 to JL). We thank Yinjie Chen for assistance with modelling analyses and Chengcheng Wang for assistance with data organization and results visualization.

## Author contributions

JL designed the study; ZH and YB acquired the Chinese patient data; ZF organized and analysed the Chinese patient data; QG and JL conducted analyses; JL wrote the paper.

## Conflict of interest

The authors declare no competing interests.

# Abstract

Language can recover after brain injury even when damage persists, but the mechanisms supporting recovery are difficult to isolate. We developed a patient-informed computational framework to investigate language impairment and relearning in large language models. Adaptation to picture descriptions from people with Broca’s and Wernicke’s aphasia revealed distinct patterns across three architectures, with changes concentrated in earlier versus later decoder layers. Targeted perturbations of decoder weights in a pretrained model induced corresponding aphasia-like profiles, unlike matched random perturbations. In separate recovery experiments, we retrained impaired models on sentence repetition or dialogue while keeping selected impairment-associated weights unchanged. Both protocols improved untrained picture descriptions, although recovery varied across architectures and linguistic domains, with dialogue showing broader transfer in most comparisons. These findings demonstrate that language function can improve without undoing selected changes associated with its impairment, providing a controlled framework for investigating how rehabilitation-like training generalizes beyond practiced tasks.

# Introduction

When a distributed system is damaged, to what extent can its remaining components support functional recovery, and which forms of experience facilitate such recovery? Aphasia following brain injury provides a window into these questions. Damage to the language system can compromise speech fluency, word retrieval, grammar and semantic organization (Goodglass, 1993; Hillis, 2007), but these abilities are not impaired uniformly across patients. Broca’s aphasia (Broca, 1865) is often associated with reduced, effortful and agrammatic speech, whereas Wernicke’s aphasia (Wernicke, 1874) is typically more fluent but less constrained in meaning and accompanied by impaired comprehension (Damasio, 1992; Matchin et al., 2020; Robson et al., 2012; Saffran et al., 1989). These clinical labels, however, do not map neatly onto single deficits or single brain regions (Bates et al., 2003; Tremblay & Dick, 2016). Patients vary along multiple behavioural dimensions (Butler et al., 2014; Casilio et al., 2025; Halai et al., 2017; Mirman et al., 2015), and lesion–symptom studies increasingly link aphasic impairments to damage across distributed language networks rather than to isolated classical language areas (Dronkers et al., 2004, 2017; Fridriksson et al., 2018). Recovery is similarly heterogeneous: some language abilities improve substantially despite persistent damage, whereas others remain impaired (Kertesz & McCabe, 1977; Pedersen et al., 2004; Wilson et al., 2023). Such improvement has been attributed in part to the functional reorganization of surviving language networks (Hartwigsen & Saur, 2019; Kiran & Thompson, 2019; Stefaniak et al., 2020; Wilson & Schneck, 2021). A central challenge is therefore to understand not only how disruptions to a distributed system produce distinct patterns of impairment, but also how the remaining system can support functional improvement and whether experience with particular language tasks generalizes to other language abilities. In patients, the inability to systematically manipulate damage and subsequent learning from identical initial states makes these questions difficult to disentangle experimentally.

Artificial neural networks provide a complementary framework for addressing these questions. Unlike biological neural systems, identical model states can be replicated, selected parameters can be perturbed or held fixed, and different training protocols can be systematically compared. These properties allow us to isolate the behavioural consequences of targeted parameter changes, determine whether impaired functions can improve without reversing selected changes, and assess how such improvement generalizes beyond practiced tasks. This approach follows the neuroconnectionist view of artificial networks as experimentally accessible computational hypotheses (Doerig et al., 2023; Richards et al., 2019; Yamins & DiCarlo, 2016), building on a long tradition of computational lesion studies in neuropsychology (Dell et al., 1997; Hinton & Shallice, 1991; Lambon Ralph et al., 2017; Plaut & Shallice, 1993; Rogers et al., 2004; Ueno et al., 2011). Recent studies demonstrating correspondences between language models and human neural responses further motivate this approach (Antonello et al., 2023; Caucheteux et al., 2023; Gao et al., 2025; Goldstein et al., 2024, 2025; Kumar et al., 2024; Schrimpf et al., 2021; Toneva et al., 2022; Tuckute et al., 2024). Multimodal large language models (LLMs) extend these possibilities to open-ended, visually grounded language production. Although recent studies have induced language deficits by perturbing selected model components (AlKhamissi et al., 2025; Honarmand et al., 2026; Roll, Kries, Gwilliams, et al., 2026; Wang et al., 2026), they have primarily focused on characterizing impairment. Whether impaired language models can recover while selected impairment-associated parameters remain fixed, and how different training experiences influence generalization to untrained language tasks, remains largely unexplored.

Here, we developed a patient-informed computational framework to investigate language impairment and relearning in multimodal LLMs (Fig. 1 and Table 1). We first characterized Broca’s, Wernicke’s and control picture descriptions from AphasiaBank (MacWhinney et al., 2011) using 11 linguistic measures spanning fluency, word retrieval, morphosyntax and semantic organization. These human-derived profiles guided the construction of synthetic training corpora and the adaptation of language models to produce distinct aphasia-like patterns. We then fine-tuned three architectures, Qwen2.5-Omni-3B (Xu et al., 2025), Phi-4-multimodal (Abouelenin et al., 2025) and Ministral3-3B-Instruct (Liu et al., 2026), to Broca-like, Wernicke-like and control profiles; perturbed sparse sets of syndrome-associated weights in intact models, with size- and norm-matched random perturbations as controls; and retrained the impaired models on sentence repetition or dialogue while the largest syndrome-associated changes were held fixed. In total, the study comprised 21 fine-tuned models (nine profile adaptations and 12 recovery runs) and, in the primary architecture, 66 lesioned model states, each evaluated on held-out picture descriptions of a kind absent from all recovery training.

We report four findings. First, the two syndromes had distinct parameter signatures that were conserved across architectures: Broca-like adaptation concentrated in early-to-middle decoder layers and Wernicke-like adaptation in late layers. Second, perturbing 5% of candidate weights selected from these signatures was sufficient to induce the corresponding syndrome in intact models, whereas matched random perturbations left production control-like. Third, with the syndrome-associated weights fixed, training on tasks that contained no picture descriptions returned picture description to the range of healthy speakers. Fourth, this transfer was not uniform: dialogue generalized more broadly than repetition in 11 of 12 architecture-by-domain comparisons, and semantic organization was the least recovered domain after dialogue training. These findings establish a controlled computational framework for investigating language disruption and relearning in distributed networks. Although artificial model recovery cannot be equated with biological recovery, the framework offers a foundation for generating testable hypotheses about how spared processing resources and different forms of language practice may contribute to functional improvement in human aphasia. Such hypotheses could inform future computational digital-patient approaches aimed at studying and ultimately improving the generalization of aphasia rehabilitation.

## Results

**A human-derived evaluation space for aphasic picture description.** We characterized 1,443 English AphasiaBank picture descriptions from 94 speakers (Supplementary Table 1) with Broca’s aphasia (360 responses), 33 with Wernicke’s aphasia (123 responses) and 287 neurologically healthy controls (960 responses) using 11 measures spanning fluency, word retrieval, morphosyntax and semantic organization (see Supplementary Table 2 and “Metrics quantifying human and model linguistic profiles” in Methods). The groups showed distinct multidimensional profiles (Fig. 2a). Broca responses were shorter and less lexically diverse, with more hesitations and immediate repetitions, reduced function-word use, higher POS-trigram surprisal and more verbless utterances. Wernicke responses were generally more fluent and occupied an intermediate position between Broca and controls, whereas both aphasic groups showed reduced image–description correspondence, global coherence and idea density. An $L_2$-regularized multinomial logistic-regression classifier trained exclusively on human responses distinguished the three profiles under speaker-grouped cross-validation (see Fig. 2b and “Syndrome classification and human-derived syndrome–impairment space” in Methods), achieving a balanced accuracy of 0.796 (95% CI [0.747, 0.843]) and macro-F1 of 0.767 (95% CI [0.717, 0.807]). Recall was 78.6% for Broca (95% CI [70.9%, 85.7%]), 65.9% for Wernicke (95% CI [52.8%, 77.1%]) and 94.3% for controls (95% CI [92.5%, 96.0%]). We then derived continuous syndrome and impairment dimensions from the human classifier coefficients (Fig. 2c). The impairment dimension contrasted the average aphasic profile with controls, whereas the syndrome dimension captured the Broca–Wernicke contrast after orthogonalization of the two directions. Both axes were centred on the human control centroid. Broca responses showed the largest displacement towards greater impairment and the Broca-like end of the syndrome dimension, whereas Wernicke responses extended towards the Wernicke-like region with a smaller impairment displacement. Domain-specific spaces for fluency, word retrieval, morphosyntax and semantic organization used orthogonalized human-centroid contrasts. All transformations were estimated exclusively from human data and subsequently held fixed, providing a common reference space for evaluating synthetic and model-generated language without refitting or rescaling.

**Synthetic training corpora matched to the human profiles.** Using the human profiles as targets, we constructed three parallel corpora of 3,000 Broca-like, 3,000 Wernicke-like and 3,000 control-like descriptions of SketchyScene training images (Zou et al., 2018) (see “Synthetic aphasia picture-description datasets” in Methods). Because generation was guided by human AphasiaBank transcripts, agreement between synthetic and human profiles is a check on corpus construction rather than an independent result. The check was passed. Group orderings matched the human data across the 11 measures (Supplementary Fig. 1a). The classifier trained only on human responses assigned the synthetic descriptions to their intended profiles with a macro-F1 of 0.874 and a balanced accuracy of 0.875, and most errors were confusions between the two aphasia-like profiles (Supplementary Fig. 1b,c). This correspondence was also evident in the domain-specific human-derived spaces (Fig. 2d). Synthetic Broca-like, Wernicke-like and control profiles occupied regions corresponding to their respective human groups, with macro-F1 ranging from 0.708 for semantic organization to 0.800 for morphosyntax. Centroid-distance analyses further showed that, across all 12 domain-by-profile comparisons, each synthetic centroid was closer to its matched human group than to the nearest non-matching group (all $p < 0.001$; Supplementary Table 3; see “Statistical analysis” in Methods). The synthetic profiles were more separable than the human responses, as expected for descriptions generated towards group-level targets, and are therefore best viewed as prototypical exemplars of the three linguistic profiles rather than samples from the patient population.

**Broca-like and Wernicke-like impairments localize to different decoder depths in three architectures.** Having verified that the synthetic corpora expressed the intended profiles, we next asked whether these profiles could be acquired by a multimodal LLM. We fine-tuned separate copies of Qwen2.5-Omni-3B on the Broca-like, Wernicke-like and control image–text corpora while keeping the visual encoder fixed (see “Profile-specific multimodal fine-tuning” in Methods). Responses to held-out images were projected, without refitting or rescaling, into the domain-specific syndrome–impairment spaces defined exclusively from human data. Across all four domains, the Broca-adapted and Wernicke-adapted models shifted towards the regions occupied by their corresponding human groups, whereas the control-adapted model remained close to the human control distribution (Fig. 3a and Supplementary Fig. 2a). Human-trained classifiers distinguished the three adapted models with macro-F1 between 0.748 and 0.811, and every adapted-model centroid was closer to its matched human group than to the nearest non-matching group (matched-minus-nearest distance difference, $\Delta d$, from $-2.17$ to $-0.58$; all 95% CIs below zero; Supplementary Table 4). The shifts were therefore syndrome-specific and did not reflect general movement away from control-like language. The same adaptation in Phi-4-multimodal and Ministral3-3B-Instruct gave macro-F1 of 0.704 to 0.759 and 0.693 to 0.843,respectively (Supplementary Fig. 3). In all architectures, all 12 domain-by-profile centroid comparisons favoured the matched human group (FDR-adjusted $p < 0.01$; Supplementary Table 4).

The two syndromes changed different parts of the language decoder. We compared where the largest 5% of weight updates fell after Broca-like and Wernicke-like adaptation (see “Parameter-update localization analysis” in Methods). In Qwen, Broca-like adaptation was relatively concentrated in early-to-middle layers and Wernicke-like adaptation in later layers, particularly layers 27 to 34 (Fig. 3b). The contrast extended across self-attention (*q, k, v* and *o*) and feed-forward (*gate, up* and *down*) projections. Phi and Ministral, which differ from Qwen in depth, showed the same ordering: Broca-related updates predominated in earlier layers and Wernicke-related updates in later layers (Fig. 3c,d). The two syndromes were therefore associated with distinct patterns of distributed reconfiguration within the language decoder, providing the basis for testing whether syndrome-associated parameters could subsequently be perturbed to causally reproduce the corresponding language deficits. Representative human and adapted-model picture descriptions for the control, Broca, and Wernicke profiles are shown in Supplementary Fig. 2c.

**Targeted parameter lesions induce the corresponding syndrome in intact models.** Adaptation shows where the two profiles differ, but an adapted model carries every change made during fine-tuning. To test whether a sparse subset was sufficient, we selected, for each syndrome, the 5% of candidate projection weights whose attenuation was most aligned with the adaptation update, and perturbed only these weights in a fresh pretrained model (see “Targeted parameter lesions” and “Lesion-dose selection” in Methods). As controls, we generated 20 random masks of identical size, each evaluated at perturbation norms matched to the Broca-targeted and Wernicke-targeted lesions. Given the computational demands of systematic lesion-dose calibration and random-lesion controls, we restricted the lesion experiments to Qwen2.5-Omni-3B, whose multilingual capabilities, particularly in Chinese, also made it well suited for assessing cross-linguistic generalization.

In English, the targeted perturbations produced differentiated profiles across the 11 linguistic measures (Supplementary Fig. 4b) and in the human-derived syndrome–impairment space (Fig. 4a, left). The Broca-targeted model shifted towards the human Broca region, whereas the Wernicke-targeted model shifted towards the human Wernicke region; random-lesion and pretrained outputs remained closer to the control-associated region. Classification across the three diagnostic profiles yielded a macro-F1 of 0.809. Centroid-distance analyses likewise showed that Broca-targeted outputs were closer to the human Broca centroid than to the nearest non-matching centroid ($\Delta d = -2.17$, 95% CI $[-2.81, -1.36]$, $p < 0.001$), while Wernicke-targeted outputs were closer to the human Wernicke centroid ($\Delta d = -1.81$, 95% CI $[-2.48, -1.14]$, $p < 0.001$). By contrast, random-lesion and pretrained outputs were preferentially aligned with the human control centroid (both $p < 0.001$, Supplementary Table 6). Representative responses showed the same qualitative dissociation: Broca-targeted descriptions were more fragmented, hesitant and structurally reduced, whereas Wernicke-targeted descriptions remained relatively fluent but were less semantically organized (Fig. 4b).

We then explored whether the English-derived perturbations produced corresponding Chinese profiles without retraining, mask reselection or dose recalibration. To reduce estimation instability with the smaller Chinese human reference sample (Supplementary Table 5), we considered five-measure sets spanning all four linguistic domains (see “Cross-language evaluation in Chinese” in Methods). In the Chinese evaluation, the Broca- and Wernicke-targeted models again occupied regions corresponding to their respective human groups, whereas random-lesion and pretrained outputs remained closer to the control-associated region (Fig. 4a, right; Supplementary Fig. 4c,d). Across 40 evaluations incorporating 20 random masks under two perturbation-norm matches, mean macro-F1 was 0.762. Centroid-distance analyses again favoured the corresponding human syndrome for the Broca-targeted model ($\Delta d = -0.95$, 95% CI $[-1.14, 0.04]$, FDR-adjusted $p = 0.032$) and the Wernicke-targeted model ($\Delta d = -0.48$, 95% CI $[-0.92, -0.01]$, FDR-adjusted $p = 0.026$), whereas random-lesion and pretrained outputs were preferentially aligned with human controls (both $p < 0.001$; Supplementary Table 6). Representative Chinese descriptions showed the same broad contrast between reduced, fragmented Broca-like output and more fluent but less semantically organized Wernicke-like output (Fig. 4b). These results show that sparse perturbations derived from syndrome-specific adaptation were sufficient to induce differentiated Broca-like and Wernicke-like production profiles in fresh pretrained models.

## Relearning restores control-like production while syndrome-associated weights remain fixed.

We next asked whether an impaired model could regain control-like production when the changes most associated with its impairment were not allowed to revert. Starting from each Broca-adapted or Wernicke-adapted model, we held the 5% of candidate weights with the largest adaptation changes at their adapted values and trained the remaining parameters on sentence repetition or dialogue-response generation (see “Constrained recovery” in Methods). Neither task contained picture descriptions, so recovery was measured as transfer to an untrained task and not as performance on the practised one.

The weights held fixed were selected by the magnitude of the adaptation change, whereas the lesioned weights were selected by its alignment with attenuation. The two sets nevertheless overlapped far more than expected by chance. Within a syndrome, they shared 43.2% and 42.5% of coordinates in Qwen (Broca and Wernicke, respectively), 47.3% and 46.2% in Phi, and 49.4% and 49.0% in Ministral, against about 5% for random masks with the same distribution across layers and projections. Across syndromes, overlap was lower: 21.56% for Broca-lesion to Wernicke-recovery masks and 20.62% for Wernicke-lesion to Broca-recovery masks in Qwen, and 28.9% to 34.6% in Phi and Ministral (20.6% to 34.6% across all three architectures; Supplementary Table 7). Recovery was thus tested with a substantial, syndrome-enriched share of the causally implicated weights fixed in place.

In Qwen, both tasks returned picture description to the range of healthy speakers in all four domains (Fig. 5a). After repetition training, control-class F1, the extent to which recovered outputs were classified as control-like, was 0.964 for fluency, 0.982 for word retrieval, 0.961 for morphosyntax and 0.997 for semantic organization; after dialogue training it was 1.0 for fluency, word retrieval and morphosyntax and 0.969 for semantic organization. In all 16 task-by-origin-by-domain comparisons, the recovered-model centroid was closer to the human control centroid than to the nearest aphasic centroid ($\Delta d$ from $-1.21$ to $-0.60$; all $p < 0.001$; Supplementary Table 8). Across training, both Broca-origin and Wernicke-origin models moved progressively from their adapted positions towards the control centroid along the impairment and syndrome axes (Fig. 5b).

**Transfer to picture description depends on the training task and the architecture**. Recovery in the other two architectures was less uniform, and the difference followed the training task (Fig. 6a). In Phi, repetition produced limited control-like classification for fluency (control-class F1 = 0.298) and word retrieval (0.276) and intermediate values for morphosyntax (0.820) and semantic organization (0.644), whereas dialogue reached 0.857 to 0.997 in all four domains (Fig. 6b). In Ministral, repetition restored fluency (0.945) but not word retrieval (0.361), morphosyntax (0.456) or semantic organization (0.122); dialogue restored fluency, word retrieval and morphosyntax (0.930 to 0.992) but left semantic organization at 0.381(Fig. 6c). After dialogue, control was significantly closer than the nearest aphasic centroid in 8/8 comparisons in Phi and 5/8 in Ministral (Supplementary Table 8).

Two regularities held across architectures. Dialogue gave higher control-class F1 than repetition in 11 of 12 architecture-by-domain comparisons, the exception being semantic organization in Qwen (0.969 versus 0.997), where both tasks were near ceiling. Averaged over domains, repetition reached 0.976, 0.509 and 0.471 in Qwen, Phi and Ministral, and dialogue 0.992, 0.921 and 0.812. In addition, semantic organization was the least recovered domain after dialogue in every architecture (tied with word retrieval in Phi), which identifies it as the domain most likely to retain a residual deficit. Dialogue and picture description both require generating new sentences that fit a context, whereas repetition requires reproducing a supplied sentence. The pattern is therefore consistent with better transfer from practice that shares the generative demand of the untrained task. The two protocols also differed in learning rate, batch size and number of updates, so the comparison does not isolate task content from the amount of training-induced change.

**Recovery engages different decoder depths depending on the initial syndrome**. Recovery training changed the unfixed weights in ways that depended on where the model had started. In Qwen, repetition produced greater relative update enrichment for the Broca-origin model in later decoder layers, particularly in attention projections, and greater enrichment for the Wernicke-origin model in selected early-layer projections. Dialogue produced smaller Broca–Wernicke differences across most of the decoder, with localized Wernicke-dominant changes in early-layer value and feed-forward projections (Fig. 7a). In Ministral, the Broca-origin model likewise showed greater relative enrichment in middle-to-late feed-forward projections after both tasks, most clearly after repetition (Fig. 7b).

These maps tend to mirror the adaptation signatures. Broca-like adaptation was concentrated in early-to-middle layers (Fig. 3b,d), and recovery from it drew relatively more on later layers; Wernicke-like adaptation was concentrated in later layers, and recovery from it drew relatively more on earlier ones. Recovery under constraint therefore tended to engage processing stages complementary to those most altered by the impairment.

## General language benchmarks across adaptation, lesioning and recovery

To place these changes in the context of general language ability, we evaluated the pretrained Qwen model and nine adapted, lesioned and recovered checkpoints on five benchmarks (Fig. 8; see “Standardized capability benchmarks” in Methods). Scores on PIQA (Bisk et al., 2020), WinoGrande (Sakaguchi et al., 2020), HellaSwag (Zellers et al., 2019), BLiMP (Warstadt et al., 2020) and SyntaxGym (Gauthier et al., 2020) remained broadly comparable across adaptation, lesioning and recovery, with the largest reductions on HellaSwag and SyntaxGym after adaptation and lesioning. Recovered checkpoints approached pretrained performance on several benchmarks.

## Discussion

We asked whether language function can be regained in a damaged system while the changes associated with its impairment persist. Using patient-defined production profiles as a fixed reference, we found that Broca-like and Wernicke-like impairments have distinct parameter signatures that are shared across architectures; that perturbing a sparse subset of the corresponding weights is sufficient to induce each syndrome in an intact model; and that models return to control-like picture description through training on other tasks while the largest syndrome-associated changes stay fixed. How far this recovery generalized depended on the training task and the architecture.

Broca- and Wernicke-like profiles were associated with different depths of the decoder in all three architectures. Broca-related updates were relatively concentrated in early-to-middle layers, whereas Wernicke-related updates were more prominent in later layers (Fig. 3b), a pattern replicated in in both Phi and Ministral (Fig. 3c,d). One possibility is that the two profiles differentially affect earlier lexical or structural representations and their later use in context-dependent generation, consistent with evidence for layer-dependent organization of linguistic information in language models (Jawahar et al., 2019; Tenney et al., 2019). This distinction is compatible with the contrasting behavioural characteristics of the two syndromes: reduced and agrammatic production in Broca’s aphasia versus relatively fluent but semantically disorganized production in Wernicke’s aphasia.

The targeted-lesion experiment supplied the causal test. Perturbations of 5% of candidate weights reproduced differentiated aphasia-like profiles in pretrained models, whereas random perturbations matched in size and norm left behaviour control-like (Fig. 4). Because the remaining fine-tuning changes were absent, these effects cannot be attributed to retaining the adapted model, and general benchmark performance was broadly preserved after lesioning (Fig. 8). The exploratory Chinese analysis suggests that some effects extend across languages, consistent with cross-linguistic commonality in the organization of human language systems (Malik-Moraleda et al., 2022) and with the observation that aphasia can affect multiple languages in bilingual speakers (Fabbro, 2001); these effects were weaker and rest on a smaller patient sample and a feature set selected on the evaluated outputs.

Recovery did not require undoing the changes most associated with the impairment. Biological recovery after injury depends in part on reorganization of surviving neural resources (Hartwigsen & Saur, 2019; Saur et al., 2006; Stefaniak et al., 2020; Wilson et al., 2023; Wilson & Schneck, 2021), but in patients the contribution of spared tissue cannot be separated experimentally from repair of damaged tissue. Here the largest syndrome-associated changes, which overlapped substantially with the weights whose perturbation induced each syndrome, were fixed by construction, and control-like picture description still re-emerged from training on tasks that contained no picture descriptions (Fig. 5). The updates that supported recovery were, in relative terms, concentrated at decoder depths complementary to those most altered by adaptation (Fig. 7). The models thus provide a concrete case in which impairment-associated parameter changes and recovered behaviour coexist. The partly complementary distributions of adaptation and recovery updates raise the possibility that functional improvement involves changes at different processing stages, although further causal analyses are needed to establish their contribution to recovery.

The repetition and dialogue tasks speak to a practical question in rehabilitation: which kinds of practice generalize to everyday communication? Both tasks restored production in Qwen, but in Phi and Ministral repetition transferred poorly to several domains, whereas dialogue transferred to most (Fig. 6). Dialogue requires new sentences that fit a context, as picture description does; repetition exercises form without generating content. The practice that transferred best was thus the one that shared the generative demand of the untrained task. Because the tasks also differed in learning rate, batch size and number of updates, this is a hypothesis and not a controlled result. It is nevertheless specific and testable, both in models, by equating the amount of parameter change across tasks, and in treatment studies, into which computational patient models (Grasemann et al., 2021; Kiran et al., 2026) could carry it. The weaker recovery of semantic organization after dialogue in all three architectures makes a second prediction: gains on fluency and grammatical measures may overstate recovery of content.

Several limitations apply. The models capture group-level production profiles, not individual patients or lesions, and computational proxies of this kind should not be equated with patients (Karetnikov et al., 2026). The adaptation corpora were synthesized from patient transcripts and are prototypical exemplars of each profile. Targeted lesions were tested only in Qwen, each condition was run once, and the evaluation covers production only; clinically grounded batteries that also test comprehension and repetition (Roll, Kries, Jin, et al., 2026) would extend it. Within these limits, the framework turns a question that cannot be posed in patients, what recovers when the damage stays, into a controlled experiment, and it yields predictions about which practice generalizes that can be taken back to patients.

## Materials and Methods

**English aphasia dataset.** We used the English picture-description data from AphasiaBank (MacWhinney et al., 2011), which contains recordings of clinician–participant interactions and transcripts formatted according to the Codes for the Human Analysis of Transcripts (CHAT). The dataset included 94 unique speakers diagnosed with Broca’s aphasia (33 females; mean age = $57.4 \pm 12.4$ years), 33 diagnosed with Wernicke’s aphasia (9 females; mean age = $67.3 \pm 11.5$ years), and 287 neurologically healthy controls (178 females; mean age = $53.0 \pm 19.4$ years). AphasiaBank includes five picture-description tasks: two single-image scenes (“Cat Rescue” and “Flood”), one four-image comic strip (“Window”), one six-image comic strip (“Umbrella”), and one 25-image picture story (“Cinderella”). We excluded the “Cinderella” task to maintain comparability with the shorter picture-description tasks. Not all participants completed every task, and some contributed multiple sessions for the same task. Each picture-description task within a transcript was treated as a separate response, yielding 1,443 task-level responses from 446 transcripts (113 Broca, 37 Wernicke and 296 control transcripts); speaker identifiers were retained for participant-level summaries and grouped analyses. The final dataset contained 360 responses from speakers with Broca’s aphasia (mean sentence length = 4.63 ± 1.82 words), 123 responses from speakers with Wernicke’s aphasia (mean sentence length = 7.19 ± 2.21 words), and 960 responses from controls (mean sentence length = 10.29 ± 2.27 words). Transcripts were processed directly from the CHAT annotations; retracings, unintelligible material, and CHAT control codes were removed before linguistic analysis. For these sentence-length summaries, response-level values were averaged within each participant, then summarized by the mean and sample standard deviation across participants, giving each participant equal weight. Dataset characteristics are summarized in Supplementary Table 1.

**Metrics quantifying human and model linguistic profiles.** Each response was quantified using 11 measures spanning fluency, word retrieval, morphosyntax and semantic organization (Supplementary Table 2). For English human records, CHAT-derived utterance units supplied with the data were retained. For Chinese human descriptions, words were segmented with jieba and sentences delimited by ideographic full stops, retaining a non-empty final segment. For generated responses, mean sentence length was computed after splitting English text on full stops and Chinese text on ideographic full stops. Word count was the total number of lexical tokens, and mean sentence length was total word count divided by the number of resulting non-empty sentences or retained English human utterances. Hesitation-marker ratio was the number of filled pauses divided by total word count (English: *uh, um, er, eh, ah, hm, hmm, mm*; Chinese: *嗯, 呃, 额*). Moving-average type-token ratio (MATTR (Covington & McFall, 2010)) was calculated with a 10-token sliding window, with full-response type-token ratio used for responses shorter than 10 tokens. Immediate-repeat ratio was the proportion of lexical tokens that immediately repeated the preceding token within the same sentence or utterance; the repeat count was reset at sentence or utterance boundaries.

Morphosyntactic measures were computed from part-of-speech and constituency analyses. English and Chinese responses were POS-tagged with spaCy 3.8.7 using en_core_web_trf 3.8.0 and zh_core_web_trf 3.8.0, respectively. Function-word ratio was the proportion of tokens tagged as determiners, adpositions, auxiliaries, pronouns, coordinating or subordinating conjunctions, or particles. POS-trigram surprisal quantified local grammatical predictability using separate English and Chinese trigram language models trained with interpolated Kneser–Ney smoothing (order 3, discount 0.75) on separate control narrative tasks. The English model used 282 “Cinderella” responses from 273 speakers; the Chinese model used 200 “Tortoise and Hare” and “Crying Wolf” responses from 99 speakers. The production models used all these reference narratives; participant-level held-out partitions recorded in the metadata were diagnostic evaluations of the POS models. Hesitation markers were removed before POS-trigram surprisal was calculated, and response-level surprisal was the mean negative base-2 log probability of each POS tag conditioned on the two preceding tags. Verbless-utterance ratio was the proportion of parsed utterances lacking the prespecified finite/verbal tags. Constituency trees were obtained with Benepar 0.2.0 using benepar_en3 for English and benepar_zh2 for Chinese; English utterances were classified as verbless when they contained none of VBD, VBP, VBZ or MD, and Chinese utterances when they contained none of VA, VC, VE or VV.

Semantic organization was quantified using ordered content-word image correspondence, global coherence and idea density. Ordered content-word CLIP score was computed with Jina

CLIP v2 (Koukounas et al., 2024). Nouns, proper nouns, verbs, adjectives, adverbs and numerals were retained in their original order after removal of a fixed list of discourse fillers, and normalized image and text embeddings were compared by cosine similarity. The reported score was 100 times the cosine similarity, clipped to the interval [0, 100], matching the scale shown in the figures. Global coherence used sentence embeddings from the pretrained Qwen2.5-Omni-3B Thinker. Text was tokenized without images, representations were taken from the final hidden layer, token states were mean-pooled over non-padding tokens and the resulting sentence vectors were $L_2$-normalized. For this measure, human and generated response texts were segmented with a shared punctuation-based sentence splitter. Duplicate sentences were removed after Unicode normalization, case folding and whitespace and trailing-punctuation removal; truncated prefixes of at least eight characters covering at least 80% of the longer sentence were also treated as duplicates. Global coherence was the mean cosine similarity over all unordered pairs of distinct retained sentence vectors. Responses with fewer than two retained sentences were treated as missing for this measure. Idea density was defined as the proportion of tokens tagged as verbs, adjectives, adverbs, adpositions, or coordinating or subordinating conjunctions among all lexical tokens. All measures were computed with the same implementation for human, synthetic and model-generated responses except where human CHAT utterance boundaries were explicitly retained, as described above.

**Synthetic aphasia picture-description datasets.** Synthetic descriptions were constructed for SketchyScene-7K (Zou et al., 2018), which contains 5,617 training and 1,113 held-out test images. We used the same ordered subset of 3,000 training images for Broca-like, Wernicke-like and control-like corpora, yielding 9,000 image–text pairs. The test split was not used for corpus construction or adaptation. Corpus construction used human AphasiaBank responses, not only numerical reference distributions. The Wernicke-like corpus was derived from 123 Wernicke picture-description responses, each reused 24 or 25 times. Noun substitutions adapted the descriptions to image content while largely preserving the source wording and sentence structure. These transcript-derived variants are not independent patient samples, and their close agreement with the human reference profiles is a corpus-construction check rather than independent validation. Broca-like and control-like descriptions were generated using a multimodal language model with human responses as profile guidance, with candidate descriptions reviewed and revised during construction. The exact generator history for the complete corpus was not retained in a form permitting bitwise regeneration. Released materials provide response measurements, image identifiers and provenance information, together with a representative synthesis workflow reconstructed from available audit materials.

**Syndrome classification and human-derived syndrome–impairment space.** We used $L_2$-regularized multinomial logistic regression fitted exclusively to human reference responses, with balanced class weights and the lbfgs solver. The joint English analysis used 1,443 complete-case responses and fixed $C = 1$. Fig. 2b shows five-fold stratified participant-grouped out-of-fold predictions with random seed 42; feature standardization was fitted separately within each training fold. It is a single grouped cross-validation realization, not an average confusion matrix or the output of nested regularization selection. The archived fold assignments were retained, with no participant shared between training and test sets within a fold. For performance intervals, source-group-qualified participant identifiers distinguished 414 participants (94 Broca, 33 Wernicke and 287 control), including different participants with the same shortened identifier. We sampled 414 participants with replacement without diagnostic stratification, retaining all responses of each sampled participant with their sampling multiplicity. The 95% percentile intervals were the 2.5th and 97.5th percentiles of 2,000 draws using random seed 42, conditional on the fixed out-of-fold predictions. A classifier fitted to all complete-case human responses was applied unchanged to the synthetic responses; Supplementary Fig. 1b used 2,000 paired image-identity bootstrap draws, keeping the three synthetic profiles together. These performance bootstraps did not refit classifiers. Domain-specific classifiers and the English and Chinese lesion classifiers instead used fixed $C = 0.1$, human-fitted median imputation and standardization, balanced class weights and a maximum of 5,000 iterations. Model outputs were classified without refitting. Classification performance and projection geometry were treated separately, as described below.

Two human-derived coordinate constructions were used. For the joint projections in Fig. 2c and Supplementary Fig. 1c, directions were obtained from a class-weighted multinomial logistic-regression classifier fitted to the 1,443 complete-case human responses, with $C = 1$. Writing the Broca, Wernicke and control coefficient vectors as $\beta_B, \beta_W$ and $\beta_C$, respectively, we defined the initial impairment and syndrome directions as $a_i = \frac{\beta_B + \beta_W}{2} - \beta_C$ and $a_s = \beta_W - \beta_B$. The syndrome direction was orthogonalized against impairment under the pooled within-group human covariance matrix $\Sigma_w$, giving $r_s = a_s - \frac{{a_s}^T \Sigma_w a_i}{{a_i}^T \Sigma_w a_i} a_i$. Both directions were then normalized to Euclidean unit length, $v_i = \frac{a_i}{\|a_i\|_2}$ and $v_s = \frac{r_s}{\|r_s\|_2}$, so that ${v_s}^T \Sigma_w v_i = 0$. Filled and open symbols in these two panels use the recorded human out-of-fold predictions from seed 42 and the corresponding human-fitted classifier for synthetic responses; their background regions are a distance-weighted 40-nearest-neighbour visualization of the human out-of-fold assignments in two dimensions, rather than exact decision boundaries of the full classifier.

For Figs. 2d, 3a, 4a, 5a,b and 6b,c, Supplementary Fig. 3, and Supplementary Tables 3, 4, 6 and 8, directions were instead defined by human-group centroids in the relevant standardized feature space. Let $\mu_B, \mu_W$ and $\mu_C$ denote the human Broca, Wernicke and control means before projection-based filtering. We defined $a_i = \frac{\mu_B + \mu_W}{2} - \mu_C$ and the unit impairment direction $v_i = \frac{a_i}{\|a_i\|_2}$. The syndrome contrast $a_s = \mu_W - \mu_B$ was then orthogonalized in the Euclidean metric, $r_s = a_s - ({a_s}^T v_i) v_i$, and normalized as $v_s = \frac{r_s}{\|r_s\|_2}$, yielding ${v_s}^T v_i = 0$. These projections used domain-specific measures except in the English and Chinese panels of Fig. 4a, which used all 11 English measures or the five selected Chinese measures. The English centroid-based analyses retained three additional responses with missing global coherence after human-fitted median imputation, giving 362 Broca, 123 Wernicke and 961 control responses before projection-based filtering.

For either construction, a standardized response $z$ was projected onto the syndrome and impairment directions, and the retained human control centroid was subtracted to place it at the origin. Within each human or model group, responses more than three group standard deviations from the mean on either projected coordinate were excluded from centroid and covariance calculations; random-lesion filtering was applied separately to each mask and norm-matching condition. The same retained samples were used for the corresponding centroid-distance statistics. Axes and inclusion masks were fixed before bootstrap resampling. Any further scatter-point subsampling or restriction of the displayed range did not alter centroids, ellipses or statistical inclusion. Ellipses show one-standard-deviation covariance contours of the retained response distributions, not confidence regions for their centroids. In Fig. 4a, the large random-lesion diamond and ellipse use all retained random responses pooled across the 40 conditions; small diamonds show the 20 mask-specific centroids after pooling the two norm-matching conditions within each mask. Classification scores were evaluated on the full model test sets without projection-based filtering.

**Profile-specific multimodal fine-tuning.** Qwen2.5-Omni-3B (Xu et al., 2025) was the primary backbone. We loaded the Thinker component and restricted adaptation to its language-generative pathway. All parameters whose names began with model. were trainable, corresponding to the token embeddings, all 36 text-decoder layers and the final normalization layer. The language-model output head and multimodal encoders remained frozen; speech-generation modules were not loaded. Separate model copies were fine-tuned on the Broca-like, Wernicke-like and control synthetic corpora, each containing descriptions of the same 3,000 SketchyScene training images. For each profile, the 3,000 examples were shuffled with seed 42 using the same index permutation. The first 2,700 examples were assigned to training, the next 150 to a development set reserved for downstream calibration, and the final 150 to validation. Final behavioural evaluation used a separate set of 100 images from the SketchyScene test split that was not used for adaptation, checkpoint selection or calibration. Each training example was formatted as a multimodal chat containing the image and the user prompt “please describe what you see in the picture, in detail, around 100 words”, with the corresponding synthetic description as the assistant response. Cross-entropy loss was computed only over assistant-response tokens.

Models were trained for three epochs with AdamW using a learning rate of $3 \times 10^{-5}$, $\beta_1 = 0.9, \beta_2 = 0.95$ and weight decay = 0.01. The micro-batch size was 2, with gradient accumulation over four micro-batches, giving an effective batch size of 8. Gradients were clipped to a maximum norm of 1.0. A linear learning-rate scheduler was used with 100 warm-up scheduler steps; its nominal horizon was set to the total number of micro-batches across the three epochs. Validation was performed every 50 micro-batches using a batch size of 1, and the checkpoint with the lowest token-weighted validation negative log-likelihood was retained. Gradient checkpointing was enabled, key-value caching was disabled, and the Python, NumPy, PyTorch and CUDA random-number generators were initialized with seed 42.

**Parameter-update localization analysis.** We used distinct quantities for the three parameter panels. For Supplementary Fig. 2b, relative Frobenius-norm change was $R_{g,j} = 100 \frac{\|W_{g,j} - W_j^{\text{base}}\|_F}{\|W_j^{\text{base}}\|_F}$, expressed as a percentage. Here $g$ denotes the adaptation group and $j$ a projection matrix. For Fig. 3b–d, we selected the globally largest 5% of absolute adaptation updates, including ties at the threshold, and calculated their mean absolute magnitude within each matrix, $m_{g,j}$. These means were min–max scaled separately within each group across all candidate projection matrices (252 for Qwen, 224 for Phi and 182 for Ministral) as $z_{g,j} = \frac{m_{g,j} - min_k m_{g,k}}{max_k m_{g,k} - min_k m_{g,k}}$; the displayed contrast was $z_{B,j} - z_{W,j}$. It describes relative localization of large updates, not an unnormalized magnitude difference. For Fig. 7, updates were measured from the corresponding adapted starting checkpoint to the recovery checkpoint. Matrix-average squared change was $u_{g,j} = \frac{\|\Delta W_{g,j}\|_F^2}{n_j}$, where $n_j$ is the full number of matrix elements, including fixed coordinates. We calculated enrichment $E_{g,j} = \frac{u_{g,j}}{\frac{\sum_k \|\Delta W_{g,k}\|_F^2}{\sum_k n_k}}$ and displayed $D_j = E_{B,j} - E_{W,j}$. The normalization population comprised the

attention and feed-forward projection matrices: 252 for Qwen (Fig. 7a) and 182 for Ministral (Fig. 7b), rather than every model parameter. Positive values indicate greater relative recovery-update enrichment for the Broca-origin model. The diverging colour scale is centred on zero.

**Targeted parameter lesions.** Candidate coordinates were defined as all scalar weights in the seven projection matrices of each of the 36 language-decoder layers: the self-attention query (*q*), key (*k*), value (*v*) and output (*o*) projections and the feed-forward *gate*, *up* and *down* projections. This yielded 252 matrices and a complete candidate population of 2,774,532,096 scalar weights. The 5% lesion fraction was defined relative to this complete candidate population. For coordinate $i$ and syndrome-specific adaptation group $g$ (Broca or Wernicke), the adaptation update was defined as $\Delta_{i,g} = W_{i,g}^{\text{adapted}} - W_i^{\text{base}}$. We then computed an adaptation-aligned attenuation score $a_{i,g} = -W_i^{\text{base}} \Delta_{i,g}$. Positive values identify coordinates for which multiplicative reduction of the pretrained weight moves that coordinate in the same signed direction as the corresponding syndrome-specific adaptation update. Coordinates were eligible for selection only when they had changed during adaptation and had a positive score, $\mathcal{E}_g = \{i : \Delta_{i,g} \neq 0 \ \wedge \ a_{i,g} > 0\}$. The target mask cardinality was fixed a priori at 5% of the complete candidate population, $K = \text{floor}(0.05\, N_{\text{candidate}}) = 138{,}726{,}604$, where $N_{\text{candidate}} = 2{,}774{,}532{,}096$ . Within each syndrome, all eligible coordinates were ranked globally across the 252 matrices by $a_{i,g}$, and the $K$ highest-scoring coordinates were selected to form the syndrome-specific mask, $M_g = \text{TopK}_{i \in \mathcal{E}_g}(a_{i,g}; K)$. Therefore, the Broca-targeted and Wernicke-targeted masks had identical cardinality, while their layerwise and submodule-wise distributions were allowed to differ according to the adaptation-aligned scores. Ties at the selection threshold were resolved deterministically in layer, component and flattened-index order. The resulting masks were then applied to fresh pretrained checkpoints by multiplicatively perturbing selected base-model weights, $W_{i,g}^{\text{lesion}} = \begin{cases} s_g W_i^{\text{base}}, & i \in M_g, \\ W_i^{\text{base}}, & i \notin M_g, \end{cases}$ where $s_g$ denotes the syndrome-specific scaling coefficient determined by the lesion-dose procedure described below.

**Lesion-dose selection.** We parameterized lesion strength by a common $L_2$ perturbation budget. The reference norm was the norm of pretrained weights selected by the Broca-targeted mask, $N_{ref} = 50.913$. With $N_g = \|W^{\text{base}} \odot M_g\|_2$, the multiplicative coefficient at nominal dose $d$ was $s_g(d) = 1 - \frac{dN_{ref}}{N_g}$. The selected doses were 1.1 for Broca and 1.0 for Wernicke, giving $s_B = -0.100$ and $s_W = 0.025$, respectively. The Broca intervention therefore reversed the sign of selected weights as well as reducing their magnitude; we describe these interventions as multiplicative perturbations, not uniformly as attenuation.

Dose selection used 150 development images disjoint from the 100 final evaluation images. Candidate doses were 0.5–1.5 in increments of 0.1, together with 2.0 and 2.5. Distances were Euclidean distances between untrimmed centroids in the full 11-measure space, after median imputation and standardization fitted to English human reference data. Among doses for which the matched human centroid was closer than either other human centroid, we selected the smallest matched distance; exact ties were resolved in favour of the lower dose. If no dose qualified, the smallest matched distance was retained and failure of preferential matching was flagged. Masks and selected doses were then held fixed for final English and Chinese evaluation.

The shaded bands in Supplementary Fig. 4a are pointwise 95% percentile intervals from 10,000 bootstrap draws. Image identities were resampled jointly across doses and targeted groups, and human participants were resampled within diagnosis, retaining all sessions and responses from each sampled participant. Human imputation, standardization and centroids were re-estimated within each draw. These full-space distances are not directly comparable with the two-dimensional distances in Supplementary Table 6. In the same 11-measure space, development and final-evaluation matched distances were 1.826 and 1.706 for Broca and 1.747 and 1.799 for Wernicke.

**Random-lesion controls.** To test whether the effects of targeted perturbation depended on the identity of the selected parameters rather than on lesion size alone, we generated 20 independent random masks from the same candidate population used for the targeted lesions. The candidate population comprised all scalar weights in the seven attention and feed-forward projection matrices across the 36 language-decoder layers. Random sampling was stratified across the resulting 252 layer-by-matrix cells. Approximately 5% of the coordinates were sampled without replacement within each cell. Integer allocations were obtained by taking the lower integer count for each cell and assigning the remaining coordinates to cells with the largest fractional remainders, yielding an exact global mask size of 138,726,604 parameters, identical to the Broca- and Wernicke-targeted masks. Because the Broca- and Wernicke-targeted masks could differ in the $L_2$ norm of their selected pretrained weights, each random mask was evaluated at two perturbation magnitudes, separately matching the selected Broca-targeted and Wernicke-targeted lesions. For random mask $M_r$ and target perturbation budget $B_g$ for syndrome $g$, the random-mask scaling coefficient was $s_{r,g} = 1 - \frac{B_g}{\left\| W^{\text{base}} \odot M_r \right\|_2}$, and selected random-mask weights were transformed as $W_i^{\text{random}} = s_{r,g} W_i^{\text{base}}, \quad i \in M_r$. This gives $\left\| W^{\text{random}} - W^{\text{base}} \right\|_2 = B_g$, so the random controls were matched to the targeted lesions in overall mask cardinality and perturbation norm while retaining independently sampled parameter identities. With 20 random masks evaluated at the two syndrome-specific perturbation budgets, the analysis comprised 40 random-lesion conditions.

**Cross-language evaluation in Chinese.** Cross-language evaluation used an existing Chinese “Cookie Theft” picture-description aphasia dataset (Bi et al., 2015; Han et al., 2013). It included 16 speakers with Broca’s aphasia (4 females; mean age = 48.9 ± 10.1 years), 11 with Wernicke’s aphasia (5 females; mean age = 47.4 ± 8.7 years), and 43 neurologically healthy controls (21 females; mean age = 49.3 ± 10.7 years). All participants were right-handed native Chinese speakers. Each participant provided a single picture description; group sentence-length summaries are means and sample standard deviations of the participant-level values, not pooled individual sentences. Mean sentence length was 4.38 ± 1.63 words for participants with Broca’s aphasia, 5.57 ± 2.22 words for those with Wernicke’s aphasia, and 10.62 ± 3.03 words for controls. The Chinese data were used exclusively for the Chinese evaluation of lesion-induced aphasia-like behaviours. Dataset characteristics are reported in Supplementary Table 5.

We generated Chinese descriptions for the same 100 SketchyScene test images used in the final English lesion evaluation, without retraining, mask reselection or dose recalibration. To reduce estimation instability with the smaller Chinese human reference sample (16 Broca, 11 Wernicke and 43 control participants), we used five rather than all 11 measures. This dimensionality reduction was a pragmatic choice, not a guarantee of projection reliability. Candidate sets included at least one measure from each of four linguistic domains—fluency, word retrieval, morphosyntax and semantic organization—yielding 189 eligible combinations. For each combination, median imputation, standardization and a class-weighted multinomial logistic-regression classifier ($C = 0.1$) were fitted only to Chinese human data. For each candidate set, we projected the 100-image Chinese outputs at Broca dose 1.1 and Wernicke dose 1.0 into its human-centroid-derived two-dimensional space, applying the common three-standard-deviation inclusion rule before calculating group centroids. We selected the combination with the smallest sum of the two matched human–lesioned distances, $D_{phenotype} = \mathrm{d}(\mu_{B,lesion}, \mu_{B,human}) + \mathrm{d}(\mu_{W,lesion}, \mu_{W,human})$, in the corresponding human-centroid-derived, filtered two-dimensional space. Here $\mu$ denotes a group centroid and $\mathrm{d}$ Euclidean distance. No macro-F1 threshold or classification-based shortlist was applied. This procedure selected mean sentence length, hesitation-marker ratio, immediate-repeat ratio, POS-trigram surprisal and idea density, with matched distances of 0.077 and 0.500 and a summed distance of 0.578 (first of 189). Macro-F1 was reported descriptively rather than used for selection.

The same 100-image Chinese outputs were used to select the representation and to report its centroid distances and classification scores. Although preprocessing, projection directions and classifiers were fitted only to human references, the model-output-based feature search prevents interpreting these results as an independent test. We therefore report the Chinese analysis as exploratory. Bootstrap intervals and FDR-adjusted one-sided tail fractions condition on the selected feature set, axes and retained samples; they do not correct for searching 189 combinations and are not selection-adjusted confirmatory evidence. All 189 combinations, input records and selection criteria are released, and all 11 Chinese profiles are shown in Supplementary Fig. 4c,d.

For the final lesion scores in Fig. 4a, each of 40 evaluations contained 100 Broca-targeted, 100 Wernicke-targeted, 100 pretrained and 100 random-lesion responses from one mask–norm condition. Expected labels were Broca and Wernicke for the corresponding targeted conditions and control for pretrained and random conditions. These are intended experimental profiles, not independent clinical diagnoses of generated responses. Averaging macro-F1 over the 40 evaluations gave 0.809 for English and 0.762 for Chinese. The targeted and pretrained responses are shared across evaluations, so these are not independent test sets. In the Chinese analysis, all random-lesion and pretrained responses were classified as control, giving identical macro-F1 values across the 40 evaluations. For the recorded lesion and recovery evaluation paths, decoding was greedy, with sampling disabled, a minimum of 32 and a maximum of 160 new tokens, and repetition penalty 1.15. Temperature and nucleus-sampling parameters were inactive. These settings describe model evaluation, not the interactive generation of the original synthetic corpus.

**Repetition and dialogue-response datasets.** Recovery training used two English corpora of 5,000 items each, presented as text. The repetition corpus comprised sentences spanning everyday, academic, literary and colloquial registers; each training example prompted the model to reproduce the sentence exactly. The dialogue corpus was constructed from 100 everyday topics and paired each context with one appropriate response and two semantic or pragmatic distractors. Although the source corpus was stored in multiple-choice form, recovery training was conditional generation: the model received the dialogue context as input and the correct response as the assistant target; distractor options were not presented as input. All examples were preceded by the fixed Qwen system prompt: “You are Qwen, a virtual human developed by the Qwen Team, Alibaba Group, capable of perceiving auditory and visual inputs, as well as generating text and speech.” Each corpus was shuffled with seed 42 and split, in shuffled order, into 4,500 training examples, 250 development examples and 250 validation examples. The development partition was reserved but was not used in the reported recovery analyses. Cross-entropy loss was computed over the complete assistant target.

**Syndrome-specific recovery masks.** Recovery used a separate parameter-selection rule from the formal causal-lesion experiment. For syndrome $g$ and parameter coordinate $i$, the adaptation update was defined as $\Delta_{i,g} = W_{i,g}^{adapted} - W_i^{\text{base}}$, and the recovery-mask score was its absolute magnitude, $r_{i,g} = |\Delta_{i,g}|$. Candidate coordinates comprised the seven self-attention and feed-forward projection matrices across all 36 decoder layers (252 matrices; 2,774,532,096 scalar weights). Coordinates with zero adaptation update were ineligible. For each syndrome, the target mask size was fixed at 5% of the complete candidate population ($\text{floor}[0.05 \times 2{,}774{,}532{,}096] = 138{,}726{,}604$), and the highest-scoring eligible coordinates were selected globally across all layers and projection types. These recovery masks were therefore distinct from the adaptation-aligned masks used for the causal perturbation experiment.

**Constrained recovery.** Each run started from the corresponding Broca-adapted or Wernicke-adapted checkpoint. Selected coordinates were held at their adapted values. Their gradients were set to zero before each optimizer step and their anchored values restored afterwards. Token embeddings, unmasked text-decoder parameters and final normalization remained trainable; multimodal components and the language-model output head remained frozen. Repetition used five epochs, micro-batch size 2, four accumulation steps (nominal effective batch size 8) and learning rate $3 \times 10^{-5}$. Dialogue used up to five epochs, micro-batch size 1, two accumulation steps (effective batch size 2) and learning rate $5 \times 10^{-5}$, with early stopping after two epochs without a validation-loss decrease exceeding 0.001. Both used AdamW with $\beta_1 = 0.9, \beta_2 = 0.95$, weight decay 0.01, gradient clipping at 1.0 and a linear schedule with 100 warm-up steps. The scheduler horizon was defined as the number of micro-batches across the requested epochs, while the scheduler advanced after each optimizer update. Within each accumulation group, each micro-batch loss was divided by the actual number of micro-batches in that group. The final incomplete group was updated and its gradients cleared before epoch-end validation; no gradients were carried across epoch boundaries. Validation was performed at the end of each epoch with batch size 1, and validation loss was the mean of the response-level token-averaged negative log-likelihoods. Both scripts retained the checkpoint with the lowest epoch-end validation loss and saved the final checkpoint separately. Recovery was evaluated on the same 100 held-out picture-description images used for model evaluation. For each recovery task and linguistic domain, outputs from the Broca- and Wernicke-origin models were pooled and treated as belonging to the control class. Control-class F1 was then used to quantify the extent to which recovered outputs were classified as control-like. In Fig. 6a, we report the percentage of responses classified as control, separately for each architecture, recovery task, adaptation origin and linguistic domain. This percentage was calculated as the number of the 100 held-out picture descriptions assigned to the control class by the fixed human-trained domain classifier.

**Standardized capability benchmarks.** The intact Qwen2.5-Omni-3B checkpoint and nine adapted, targeted-lesion, and recovery checkpoints were evaluated on five English benchmarks spanning physical commonsense, coreference, situational commonsense, and grammatical knowledge. The Physical Interaction: Question Answering benchmark (PIQA) (Bisk et al., 2020) presents a goal with two candidate solutions and tests physical commonsense knowledge about object properties, affordances, and everyday actions. WinoGrande (Sakaguchi et al., 2020) presents a sentence containing a blank with two candidate noun phrases and tests commonsense-dependent coreference resolution. HellaSwag (Zellers et al., 2019) presents an event or activity context with four candidate continuations and tests whether the model can identify the most plausible next event. The Benchmark of Linguistic Minimal Pairs (BLiMP) (Warstadt et al., 2020) pairs a grammatical sentence with a minimally different ungrammatical sentence and tests sensitivity to English syntactic, morphological, and semantic constraints. SyntaxGym (Gauthier et al., 2020) organizes sentences into controlled experimental conditions and regions and tests whether model surprisal satisfies targeted predictions about syntactic generalizations. PIQA, WinoGrande, and HellaSwag were scored zero-shot by selecting the candidate with the highest length-normalized conditional log probability; BLiMP was scored according to whether the grammatical member received the higher full-sentence log probability; and SyntaxGym evaluated region-level surprisals against each suite’s official prediction formulas, with identical examples presented in identical order to every checkpoint.

**Statistical analysis.** Correspondence between model and human language profiles was assessed in the human-centroid-derived spaces defined above. Supplementary Tables 3, 4 and 8 used domain-specific spaces, and Supplementary Table 6 used the English and Chinese joint spaces. In Supplementary Tables 4 and 8, Qwen and Phi used retained projected samples. Ministral used all 100 model outputs per condition and untrimmed human reference samples; its intervals describe the full-sample analysis. For retained projected means $\overline{y}_g$ and $\overline{y}_h$, centroid distance was $\mathrm{d}(g, h) = \|\overline{y}_g - \overline{y}_h\|_2$. Each model centroid was compared with its matched human group and the nearest non-matching human group. Human control was the prespecified target for recovery and for random-lesion and pretrained outputs. The comparison statistic was $\Delta = \mathrm{d}(\text{model}, \text{matched}) - \mathrm{d}(\text{model}, \text{nearest other})$, with negative values indicating closer correspondence to the matched group. The nearest non-matching group was identified from the observed retained centroids and held fixed during resampling.

Uncertainty was estimated with 5,000 non-parametric bootstrap draws for non-random model groups. Human responses were resampled by participant, retaining all eligible responses from each sampled participant, whereas model responses were resample individually. Random-lesion comparisons used 10,000 hierarchical draws: the 20 masks were resampled with replacement, both norm-matching conditions were retained for each sampled mask, and responses were independently resampled within each condition. Random centroids were calculated by pooling all resampled responses, as for the observed centroid. Group centroids, distances and their paired difference were recomputed in each draw without refitting the axes or repeating the inclusion filter. Two-sided 95% percentile CIs use bootstrap quantiles 0.025 and 0.975, conditional on fixed axes and retained samples. Bootstrap bias may place point estimates outside these intervals. The one-sided bootstrap $p$ value was the proportion of draws with $\Delta \geq 0$. False-discovery-rate (FDR; Benjamini & Hochberg, 1995) adjustment was used across 12 comparisons in Supplementary Table 3 and eight in Supplementary Table 6, and separately within each architecture across 12 adaptation comparisons in Supplementary Table 4 and 16 recovery comparisons in Supplementary Table 8.

**Cross-model replication with Phi-4-multimodal.** We repeated profile-specific adaptation, parameter-update localization and constrained recovery using Phi-4-multimodal (Abouelenin et al., 2025) (Fig. 3c, Fig. 6b, and the top row of Supplementary Fig. 3). Separate copies were adapted to the same Broca-like, Wernicke-like and control corpora, each comprising 3,000 image–text pairs split into 2,700 training, 150 development and 150 validation examples with seed 42. Only the dense language-decoder layers and final normalization were trainable. Adaptation used the picture-description prompt and assistant-response cross-entropy loss described above, with three epochs, AdamW, learning rate $3 \times 10^{-5}$, micro-batch size 1, eight accumulation steps and 50 warm-up optimizer steps. The checkpoint with the lowest token-weighted validation loss was retained. For the localization heatmap, we selected the globally largest 5% of absolute adapted-minus-pretrained weight changes separately for Broca and Wernicke. Selected absolute changes were averaged within each of 224 logical projection matrices spanning 32 decoder layers and seven projection types (*q, k, v, o, gate, up* and *down*), with fused projections separated into their logical components. Recovery started from the corresponding aphasia-adapted checkpoint and held an exact global top-5% subset of adaptation-associated projection weights at their adapted values by zeroing their gradients and restoring their values after each optimizer update. The same tasks and corpora were used. Picture descriptions were evaluated on the same 100-image probe using the fixed human-derived linguistic measures, classifiers and projection spaces.

**Cross-model replication with Ministral.** We repeated profile-specific adaptation, parameter-update localization and constrained recovery using Ministral3-3B-Instruct (Liu et al., 2026) (Fig. 3d, Fig. 6c, and the bottom row of Supplementary Fig. 3). Separate copies were adapted to the same Broca-like, Wernicke-like and control corpora, with the same 2,700/150/150 training, development and validation split and seed 42. Only the language-decoder layers and final normalization were trainable. Adaptation used the model-specific chat template and assistant-response cross-entropy loss, with up to nine epochs, AdamW, learning rate $5 \times 10^{-6}$, micro-batch size 2, four accumulation steps and 10 warm-up optimizer steps. The checkpoint with the lowest token-weighted validation loss was retained. Localization and recovery-mask selection used the globally largest 5% of absolute adapted-minus-pretrained weight changes, separately for Broca and Wernicke, across 182 projection matrices spanning 26 decoder layers and seven projection types (*q, k, v, o, gate, up* and *down*). Each mask contained 151,309,516 of 3,026,190,336 candidate weights. Recovery held these weights at their adapted values by zeroing their gradients and restoring their values after each optimizer update. Repetition and dialogue used the same corpora as above, with learning rates $3 \times 10^{-5}$ and $5 \times 10^{-5}$, respectively. The reported repetition runs used micro-batch size 2 without gradient accumulation (effective batch size 2) and a fixed endpoint of 9,000 optimizer steps (four epochs). Dialogue used micro-batch size 1 with two accumulation steps (effective batch size 2), up to five epochs, and the minimum-validation-loss checkpoint at 4,500 optimizer steps. These endpoints applied to both adaptation origins. Picture descriptions were evaluated on all 100 held-out images using the same fixed human-derived linguistic measures, classifiers and projection spaces.

**Overlap between lesion and recovery masks.** For each architecture and syndrome, we counted the coordinates shared by the lesion mask $L$ and the recovery mask $R$, which have the same size $K$, and report $\frac{|L \cap R|}{K}$ and the Jaccard index $\frac{|L \cap R|}{|L \cup R|}$. Within-syndrome comparisons pair the lesion and recovery masks of the same syndrome; cross-syndrome comparisons pair the lesion mask of one syndrome with the recovery mask of the other. The chance expectation was computed for random masks with the same number of coordinates in each layer-by-projection matrix (Supplementary Table 7).

**Software and reproducibility.** Training used Python 3.12, PyTorch 2.9.1, CUDA 12.8, Hugging Face Transformers 4.53.3 and Accelerate 1.12.0 on Ubuntu 22.04; model-side experiments used an NVIDIA RTX PRO 6000 GPU with 96 GB memory, consuming a total of approximately 6,000 GPU hours. Linguistic analyses were performed separately in Python 3.10.18 using spaCy 3.8.7 with en_core_web_trf 3.8.0 for English and zh_core_web_trf 3.8.0 for Chinese. Constituency parsing used Benepar 0.2.0 with benepar_en3 and benepar_zh2. NLTK 3.9.2 was used for POS-trigram language modelling. Adaptation and recovery used seed 42 for splitting, shuffling and random initialization. The 20 random masks used distinct seeds and layer-by-projection stratification.

## Data and code availability

The English aphasia data are available through AphasiaBank, subject to its standard access procedures. The Chinese aphasia dataset is available from the corresponding authors upon reasonable request. An interactive demonstration of the study is available. Upon acceptance of this manuscript for journal publication, we will publicly release the study code and all data generated in this study that we are permitted to share.

## References

Abouelenin, A., Ashfaq, A., Atkinson, A., Awadalla, H., Bach, N., Bao, J., Benhaim, A., Cai, M., Chaudhary, V., Chen, C., Chen, D., Chen, D., Chen, J., Chen, W., Chen, Y.-C., Chen, Y., Dai, Q., Dai, X., Fan, R., … Zhou, X. (2025). *Phi-4-mini technical report: Compact yet powerful multimodal language models via mixture-of-LoRAs* (arXiv:2503.01743). arXiv.

AlKhamissi, B., Tuckute, G., Bosselut, A., & Schrimpf, M. (2025). The LLM language network: A neuroscientific approach for identifying causally task-relevant units. In L. Chiruzzo, A. Ritter, & L. Wang (Eds.), *Proceedings of the 2025 Conference of the Nations of the Americas Chapter of the Association for Computational Linguistics: Human Language Technologies (Volume 1: Long Papers)* (pp. 10887–10911). Association for Computational Linguistics.

Antonello, R. J., Vaidya, A. R., & Huth, A. G. (2023). Scaling laws for language encoding models in fMRI. *Advances in Neural Information Processing Systems*, *36*, 21895–21907.

Bates, E., Wilson, S. M., Saygin, A. P., Dick, F., Sereno, M. I., Knight, R. T., & Dronkers, N. F. (2003). Voxel-based lesion–symptom mapping. *Nature Neuroscience*, *6*(5), Article 5.

Benjamini, Y., & Hochberg, Y. (1995). Controlling the false discovery rate: A practical and powerful approach to multiple testing. *Journal of the Royal Statistical Society. Series B (Methodological)*, *57*(1), 289–300.

Bi, Y., Han, Z., Zhong, S., Ma, Y., Gong, G., Huang, R., Song, L., Fang, Y., He, Y., & Caramazza, A. (2015). The white matter structural network underlying human tool use and tool understanding. *The Journal of Neuroscience*, *35*(17), 6822–6835.

Bisk, Y., Zellers, R., Le Bras, R., Gao, J., & Choi, Y. (2020). PIQA: Reasoning about physical commonsense in natural language. *Proceedings of the AAAI Conference on Artificial Intelligence*, *34*(05), 7432–7439.

Broca, P. (1865). Sur le siège de la faculté du langage articulé. *Bulletins et Mémoires de la Société d’Anthropologie de Paris*, *6*(1), 377–393.

Butler, R. A., Lambon Ralph, M. A., & Woollams, A. M. (2014). Capturing multidimensionality in stroke aphasia: Mapping principal behavioural components to neural structures. *Brain*, *137*(12), 3248–3266.

Casilio, M., Kasdan, A. V., Bryan, K., Shibata, K., Schneck, S. M., Levy, D. F., Entrup, J. L., Onuscheck, C., De Riesthal, M., & Wilson, S. M. (2025). Four dimensions of naturalistic language production in aphasia after stroke. *Brain*, *148*(1), 291–312.

Caucheteux, C., Gramfort, A., & King, J.-R. (2023). Evidence of a predictive coding hierarchy in the human brain listening to speech. *Nature Human Behaviour*, *7*(3), 430–441.

Covington, M. A., & McFall, J. D. (2010). Cutting the Gordian knot: The moving-average type–token ratio (MATTR). *Journal of Quantitative Linguistics*, *17*(2), 94–100.

Damasio, A. R. (1992). Aphasia. *The New England Journal of Medicine*, *326*(8), 531–539.

Dell, G. S., Schwartz, M. F., Martin, N., Saffran, E. M., & Gagnon, D. A. (1997). Lexical access in aphasic and nonaphasic speakers. *Psychological Review*, *104*(4), 801–838.

Doerig, A., Sommers, R. P., Seeliger, K., Richards, B., Ismael, J., Lindsay, G. W., Kording, K. P., Konkle, T., van Gerven, M. A. J., Kriegeskorte, N., & Kietzmann, T. C. (2023). The neuroconnectionist research programme. *Nature Reviews Neuroscience*, *24*(7), 431–450.

Dronkers, N. F., Ivanova, M. V., & Baldo, J. V. (2017). What do language disorders reveal about brain–language relationships? From classic models to network approaches. *Journal of the International Neuropsychological Society : JINS*, *23*(9–10), 741–754.

Dronkers, N. F., Wilkins, D. P., Van Valin, R. D., Redfern, B. B., & Jaeger, J. J. (2004). Lesion analysis of the brain areas involved in language comprehension. *Cognition*, *92*(1–2), 145–177.

Fabbro, F. (2001). The bilingual brain: Bilingual aphasia. *Brain and Language*, *79*(2), 201–210.

Fridriksson, J., Den Ouden, D.-B., Hillis, A. E., Hickok, G., Rorden, C., Basilakos, A., Yourganov, G., & Bonilha, L. (2018). Anatomy of aphasia revisited. *Brain*, *141*(3), 848–862.

Gao, C., Ma, Z., Chen, J., Li, P., Huang, S., & Li, J. (2025). Increasing alignment of large language models with language processing in the human brain. *Nature Computational Science*, *5*(11), 1080–1090.

Gauthier, J., Hu, J., Wilcox, E., Qian, P., & Levy, R. (2020). SyntaxGym: An online platform for targeted evaluation of language models. In A. Celikyilmaz & T.-H. Wen (Eds.), *Proceedings of the 58th Annual Meeting of the Association for Computational Linguistics: System Demonstrations* (pp. 70–76). Association for Computational Linguistics.

Goldstein, A., Grinstein-Dabush, A., Schain, M., Wang, H., Hong, Z., Aubrey, B., Nastase, S. A., Zada, Z., Ham, E., Feder, A., Gazula, H., Buchnik, E., Doyle, W., Devore, S., Dugan, P., Reichart, R., Friedman, D., Brenner, M., Hassidim, A., … Hasson, U. (2024). Alignment of brain embeddings and artificial contextual embeddings in natural language points to common geometric patterns. *Nature Communications*, *15*(1), 2768.

Goldstein, A., Wang, H., Niekerken, L., Schain, M., Zada, Z., Aubrey, B., Sheffer, T., Nastase, S. A., Gazula, H., Singh, A., Rao, A., Choe, G., Kim, C., Doyle, W., Friedman, D., Devore, S., Dugan, P., Hassidim, A., Brenner, M., … Hasson, U. (2025). A unified acoustic-to-speech-to-language embedding space captures the neural basis of natural language processing in everyday conversations. *Nature Human Behaviour*, *9*(5), 1041–1055.

Goodglass, H. (1993). *Understanding aphasia* (pp. xii, 297). Academic Press.

Grasemann, U., Peñaloza, C., Dekhtyar, M., Miikkulainen, R., & Kiran, S. (2021). Predicting language treatment response in bilingual aphasia using neural network-based patient models. *Scientific Reports*, *11*(1), 10497.

Halai, A. D., Woollams, A. M., & Lambon Ralph, M. A. (2017). Using principal component analysis to capture individual differences within a unified neuropsychological model of chronic post-stroke aphasia: Revealing the unique neural correlates of speech fluency, phonology and semantics. *Cortex*, *86*, 275–289.

Han, Z., Ma, Y., Gong, G., He, Y., Caramazza, A., & Bi, Y. (2013). White matter structural connectivity underlying semantic processing: Evidence from brain damaged patients. *Brain*, *136*(10), 2952–2965.

Hartwigsen, G., & Saur, D. (2019). Neuroimaging of stroke recovery from aphasia – Insights into plasticity of the human language network. *NeuroImage*, *190*, 14–31.

Hillis, A. E. (2007). Aphasia: Progress in the last quarter of a century. *Neurology*, *69*(2), 200–213.

Hinton, G. E., & Shallice, T. (1991). Lesioning an attractor network: Investigations of acquired dyslexia. *Psychological Review*, *98*(1), 74–95.

Honarmand, M., Sharma, A., AlKhamissi, B., Mehrer, J., & Schrimpf, M. (2026). Inducing dyslexia in vision language models. *ICLR*.

Jawahar, G., Sagot, B., & Seddah, D. (2019). What does BERT learn about the structure of language? In A. Korhonen, D. Traum, & L. Màrquez (Eds.), *Proceedings of the 57th Annual Meeting of the Association for Computational Linguistics* (pp. 3651–3657). Association for Computational Linguistics.

Karetnikov, N., Rahwan, I., & Svetinovic, D. (2026). Large language models as human proxies. *Nature Computational Science*.

Kertesz, A., & McCabe, P. (1977). Recovery patterns and prognosis in aphasia. *Brain*, *100*(1), 1–18.

Kiran, S., Carpenter, E., Grasemann, U., Scimeca, M., Marte, M. J., Russell-Meill, M., Peñaloza, C., Tripodis, Y., & Miikkulainen, R. (2026). Predicting bilingual aphasia treatment outcomes using digital twins: A double-blind randomized controlled trial. *Npj Digital Medicine*, *9*(1), 454.

Kiran, S., & Thompson, C. K. (2019). Neuroplasticity of language networks in aphasia: Advances, updates, and future challenges. *Frontiers in Neurology*, *10*, 295.

Koukounas, A., Mastrapas, G., Wang, B., Akram, M. K., Eslami, S., Günther, M., Mohr, I., Sturua, S., Martens, S., Wang, N., & Xiao, H. (2024). *jina-clip-v2: Multilingual multimodal embeddings for text and images* (2412.08802). arXiv.

Kumar, S., Sumers, T. R., Yamakoshi, T., Goldstein, A., Hasson, U., Norman, K. A., Griffiths, T. L., Hawkins, R. D., & Nastase, S. A. (2024). Shared functional specialization in transformer-based language models and the human brain. *Nature Communications*, *15*(1), 5523.

Lambon Ralph, M. A., Jefferies, E., Patterson, K., & Rogers, T. T. (2017). The neural and computational bases of semantic cognition. *Nature Reviews Neuroscience*, *18*(1), 42–55.

Liu, A. H., Khandelwal, K., Subramanian, S., Jouault, V., Rastogi, A., Sadé, A., Jeffares, A., Jiang, A., Cahill, A., Gavaudan, A., Sablayrolles, A., Héliou, A., You, A., Ehrenberg, A., Lo, A., Eliseev, A., Calvi, A., Sooriyarachchi, A., Bout, B., … Ramzi, Z. (2026). *Ministral 3* (arXiv:2601.08584). arXiv.

MacWhinney, B., Fromm, D., Forbes, M., & Holland, A. (2011). AphasiaBank: Methods for studying discourse. *Aphasiology*, *25*(11), 1286–1307.

Malik-Moraleda, S., Ayyash, D., Gallée, J., Affourtit, J., Hoffmann, M., Mineroff, Z., Jouravlev, O., & Fedorenko, E. (2022). An investigation across 45 languages and 12 language families reveals a universal language network. *Nature Neuroscience*, *25*(8), Article 8.

Matchin, W., Basilakos, A., Stark, B. C., den Ouden, D.-B., Fridriksson, J., & Hickok, G. (2020). Agrammatism and paragrammatism: A cortical double dissociation revealed by lesion-symptom mapping. *Neurobiology of Language*, *1*(2), 208–225.

Mirman, D., Chen, Q., Zhang, Y., Wang, Z., Faseyitan, O. K., Coslett, H. B., & Schwartz, M. F. (2015). Neural organization of spoken language revealed by lesion–symptom mapping. *Nature Communications*, *6*(1), 6762.

Pedersen, P. M., Vinter, K., & Olsen, T. S. (2004). Aphasia after stroke: Type, severity and prognosis. The Copenhagen aphasia study. *Cerebrovascular Diseases*, *17*(1), 35–43.

Plaut, D. C., & Shallice, T. (1993). Deep dyslexia: A case study of connectionist neuropsychology. *Cognitive Neuropsychology*, *10*(5), 377–500.

Richards, B. A., Lillicrap, T. P., Beaudoin, P., Bengio, Y., Bogacz, R., Christensen, A., Clopath, C., Costa, R. P., de Berker, A., Ganguli, S., Gillon, C. J., Hafner, D., Kepecs, A., Kriegeskorte, N., Latham, P., Lindsay, G. W., Miller, K. D., Naud, R., Pack, C. C., … Kording, K. P. (2019). A deep learning framework for neuroscience. *Nature Neuroscience*, *22*(11), Article 11.

Robson, H., Sage, K., & Lambon Ralph, M. A. (2012). Wernicke’s aphasia reflects a combination of acoustic-phonological and semantic control deficits: A case-series comparison of Wernicke’s aphasia, semantic dementia and semantic aphasia. *Neuropsychologia*, *50*(2), 266–275.

Rogers, T. T., Lambon Ralph, M. A., Garrard, P., Bozeat, S., McClelland, J. L., Hodges, J. R., & Patterson, K. (2004). Structure and deterioration of semantic memory: A neuropsychological and computational investigation. *Psychological Review*, *111*(1), 205–235.

Roll, N., Kries, J., Gwilliams, L., & Shain, C. (2026). *Artificial aphasias in lesioned language models* (arXiv:2605.16222). arXiv.

Roll, N., Kries, J., Jin, F., Wang, C., Finley, A. M., Sumner, M., Shain, C., & Gwilliams, L. (2026). The text aphasia battery (TAB): A clinically-grounded benchmark for aphasia-like deficits in language models. In A. Zirikly, K. Bar, S. MacAvaney, M. Ireland, Y. Ophir, D. Atzil-Slonim, V. Varadarajan, S. Bedrick, & B. Desmet (Eds.), *Proceedings of the 11th Workshop on Computational Linguistics and Clinical Psychology (CLPsych 2026)* (pp. 340–354). Association for Computational Linguistics.

Saffran, E. M., Berndt, R. S., & Schwartz, M. F. (1989). The quantitative analysis of agrammatic production: Procedure and data. *Brain and Language*, *37*(3), 440–479.

Sakaguchi, K., Le Bras, R., Bhagavatula, C., & Choi, Y. (2020). WinoGrande: An adversarial Winograd schema challenge at scale. *Proceedings of the AAAI Conference on Artificial Intelligence*, *34*(05), 8732–8740.

Saur, D., Lange, R., Baumgaertner, A., Schraknepper, V., Willmes, K., Rijntjes, M., & Weiller, C. (2006). Dynamics of language reorganization after stroke. *Brain*, *129*(6), 1371–1384.

Schrimpf, M., Blank, I. A., Tuckute, G., Kauf, C., Hosseini, E. A., Kanwisher, N., Tenenbaum, J. B., & Fedorenko, E. (2021). The neural architecture of language: Integrative modeling converges on predictive processing. *Proceedings of the National Academy of Sciences*, *118*(45), e2105646118.

Stefaniak, J. D., Halai, A. D., & Lambon Ralph, M. A. (2020). The neural and neurocomputational bases of recovery from post-stroke aphasia. *Nature Reviews Neurology*, *16*(1), 43–55.

Tenney, I., Das, D., & Pavlick, E. (2019). BERT rediscovers the classical NLP pipeline. In A. Korhonen, D. Traum, & L. Màrquez (Eds.), *Proceedings of the 57th Annual Meeting of the Association for Computational Linguistics* (pp. 4593–4601). Association for Computational Linguistics.

Toneva, M., Mitchell, T. M., & Wehbe, L. (2022). Combining computational controls with natural text reveals aspects of meaning composition. *Nature Computational Science*, *2*(11), Article 11.

Tremblay, P., & Dick, A. S. (2016). Broca and Wernicke are dead, or moving past the classic model of language neurobiology. *Brain and Language*, *162*, 60–71.

Tuckute, G., Sathe, A., Srikant, S., Taliaferro, M., Wang, M., Schrimpf, M., Kay, K., & Fedorenko, E. (2024). Driving and suppressing the human language network using large language models. *Nature Human Behaviour*, *8*(3), 544–561.

Ueno, T., Saito, S., Rogers, T. T., & Lambon Ralph, M. A. (2011). Lichtheim 2: Synthesizing aphasia and the neural basis of language in a neurocomputational model of the dual dorsal-ventral language pathways. *Neuron*, *72*(2), 385–396.

Wang, Y., Zheng, J., Sun, J., Zhang, Y., Ye, C., Li, J., Zong, C., & Wang, S. (2026). *Component-level lesioning of language models reveals clinically aligned aphasia phenotypes* (arXiv:2601.19723). arXiv.

Warstadt, A., Parrish, A., Liu, H., Mohananey, A., Peng, W., Wang, S.-F., & Bowman, S. R. (2020). BLiMP: The benchmark of linguistic minimal pairs for English. *Transactions of the Association for Computational Linguistics*, *8*, 377–392.

Wernicke, C. (1874). *Der aphasische Symptomencomplex: Eine psychologische Studie auf anatomischer Basis*. Cohn & Weigert.

Wilson, S. M., Entrup, J. L., Schneck, S. M., Onuscheck, C. F., Levy, D. F., Rahman, M., Willey, E., Casilio, M., Yen, M., Brito, A. C., Kam, W., Davis, L. T., de Riesthal, M., & Kirshner, H. S. (2023). Recovery from aphasia in the first year after stroke. *Brain*, *146*(3), 1021–1039.

Wilson, S. M., & Schneck, S. M. (2021). Neuroplasticity in post-stroke aphasia: A systematic review and meta-analysis of functional imaging studies of reorganization of language processing. *Neurobiology of Language*, *2*(1), 22–82.

Xu, J., Guo, Z., He, J., Hu, H., He, T., Bai, S., Chen, K., Wang, J., Fan, Y., Dang, K., Zhang, B., Wang, X., Chu, Y., & Lin, J. (2025). *Qwen2.5-Omni technical report* (arXiv:2503.20215). arXiv.

Yamins, D. L. K., & DiCarlo, J. J. (2016). Using goal-driven deep learning models to understand sensory cortex. *Nature Neuroscience*, *19*(3), Article 3.

Zellers, R., Holtzman, A., Bisk, Y., Farhadi, A., & Choi, Y. (2019). HellaSwag: Can a machine really finish your sentence? *Proceedings of the 57th Annual Meeting of the Association for Computational Linguistics*, 4791–4800.

Zou, C., Yu, Q., Du, R., Mo, H., Song, Y.-Z., Xiang, T., Gao, C., Chen, B., & Zhang, H. (2018). SketchyScene: Richly-annotated scene sketches. In V. Ferrari, M. Hebert, C. Sminchisescu, & Y. Weiss (Eds.), *Computer Vision – ECCV 2018* (Vol. 11219, pp. 438–454). Springer International Publishing.

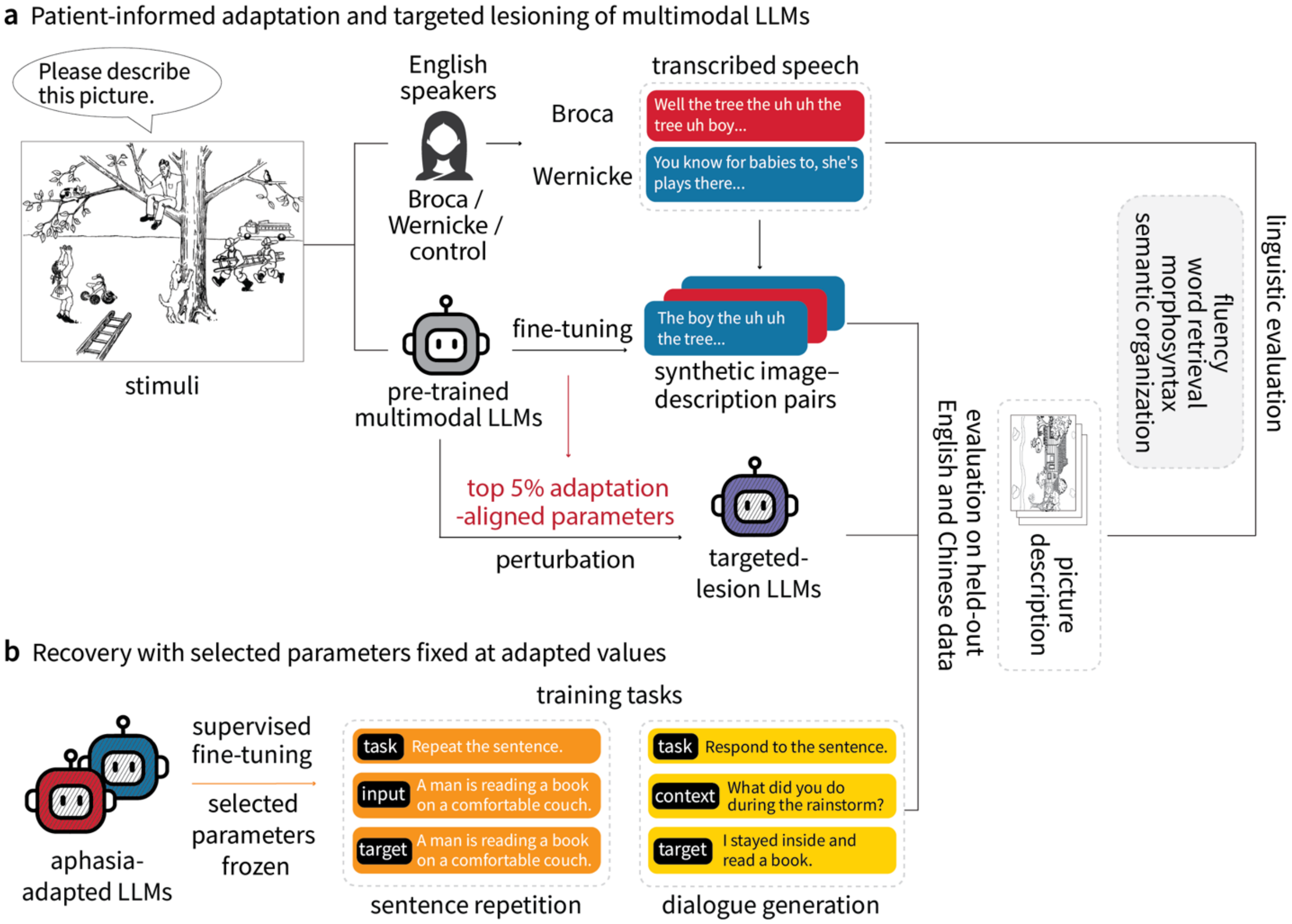

**Fig. 1.** Patient-informed targeted lesioning and constrained recovery in multimodal LLMs. **a,** Broca-like, Wernicke-like and control profiles derived from AphasiaBank were used to construct synthetic image–text corpora and fine-tune separate models. The top 5% of adaptation-aligned parameters were perturbed in fresh pretrained models and evaluated on held-out English and Chinese picture descriptions. **b,** In separate recovery experiments, the top 5% of parameters showing the largest adaptation changes were fixed at their adapted values while the remaining trainable parameters were updated using sentence repetition or dialogue-response generation. Recovery was assessed on held-out English picture descriptions using the same evaluation framework.

**Table 1.** Experimental design across three architectures. Candidate weights are the scalar weights of the seven attention and feed-forward projection matrices in every decoder layer; lesion and recovery masks each contain 5% of them. Final model states were evaluated on 100 held-out images with 11 measures in four linguistic domains.

| | Qwen2.5-Omni-3B | Phi-4-multimodal | Ministral |
| --- | --- | --- | --- |
| **Decoder layers** | 36 | 32 | 26 |
| **Candidate weights** | 2,774,532,096 | 3,221,225,472 | 3,026,190,336 |
| **Mask size (5%)** | 138,726,604 | 161,061,273 | 151,309,516 |
| **Profile adaptation** | Broca, Wernicke, control | Broca, Wernicke, control | Broca, Wernicke, control |
| **Constrained recovery** | 2 origins × 2 tasks | 2 origins × 2 tasks | 2 origins × 2 tasks |
| **Capability benchmarks** | 5 benchmarks × 10 checkpoints | — | — |
| **Targeted lesions** | 2 syndromes × 13 doses | — | — |
| **Random-lesion controls** | 20 masks × 2 norm matches | — | — |
| **Lesion evaluation** | English; Chinese | — | — |

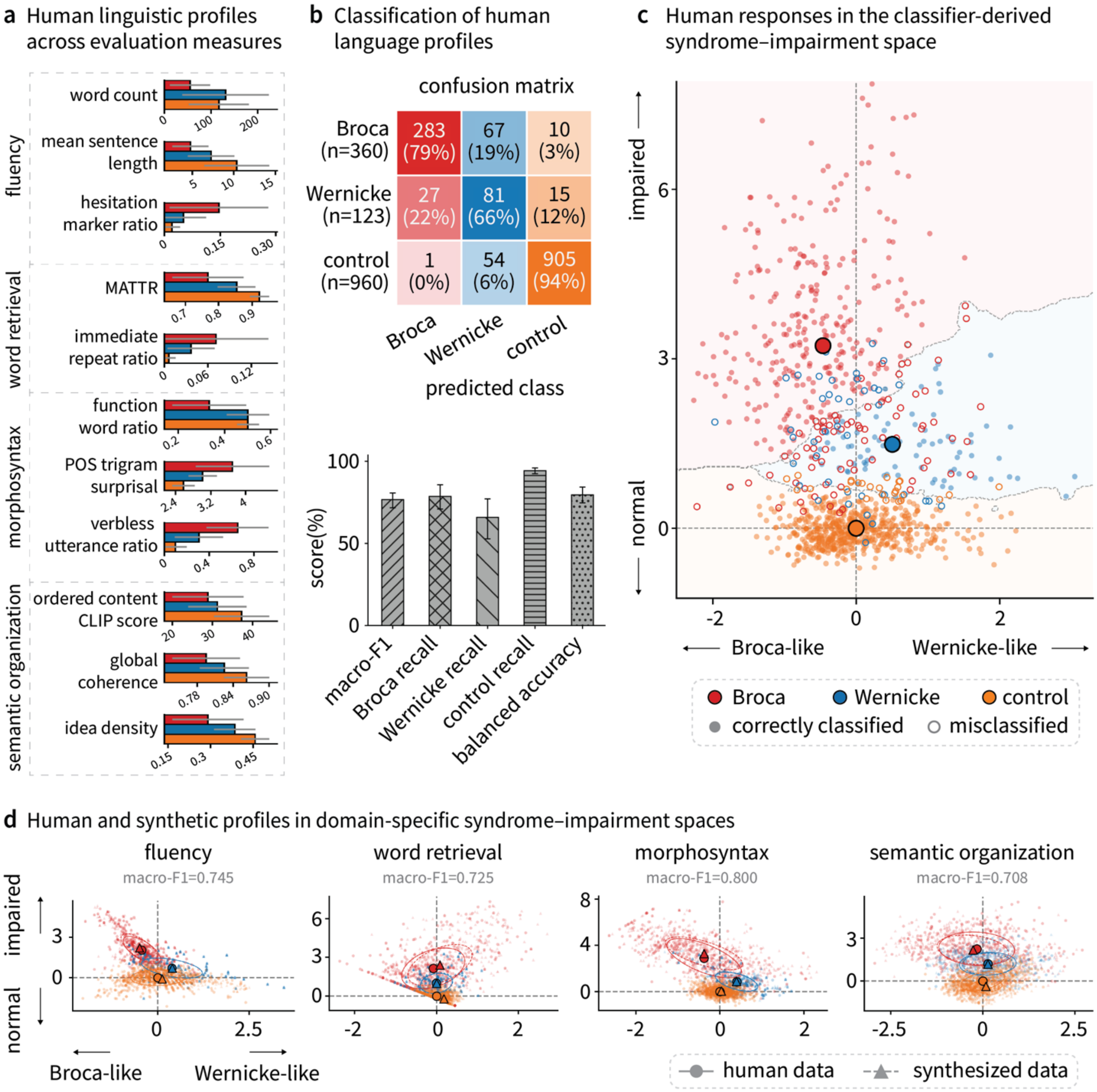

**Fig. 2.** Human-derived linguistic features distinguish aphasic syndromes and capture synthetic profiles. **a,** English AphasiaBank responses across 11 linguistic measures (mean ± s.d.). **b,** Response-level out-of-fold classification of human profiles using participant-grouped five-fold cross-validation. The confusion matrix shows counts and row percentages; lower bars show macro-F1, class-specific recall and balanced accuracy with 95% participant-cluster bootstrap intervals. **c,** Human responses in the joint syndrome–impairment space; large circles indicate group centroids, and filled/open symbols correct/incorrect classifications. **d,** Human and synthetic responses in four domain-specific syndrome–impairment spaces. Circles and triangles indicate human and synthetic centroids, ellipses show 1-s.d. covariance regions, and macro-F1 reports classification of synthetic outputs by human-trained classifiers.

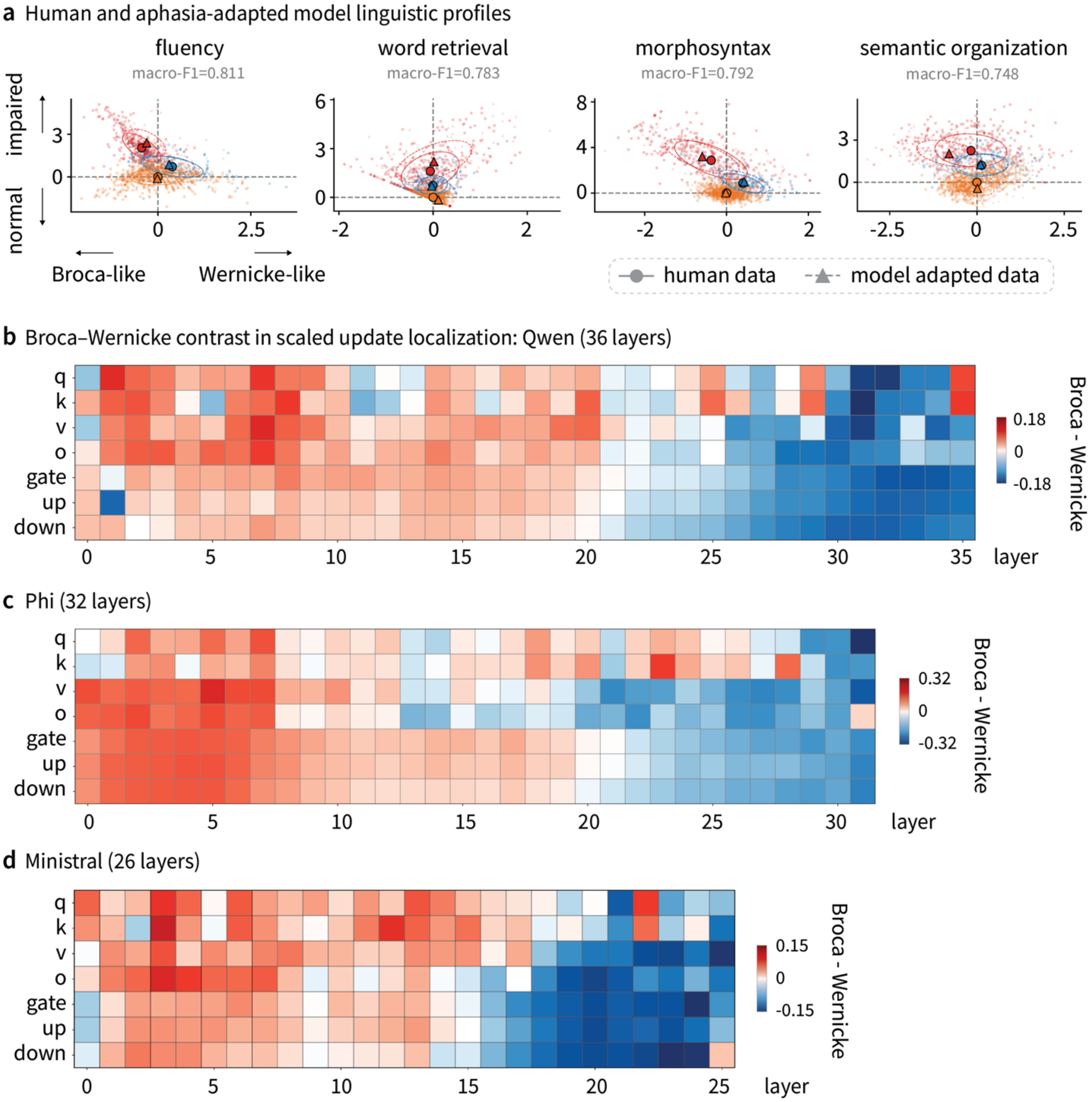

**Fig. 3.** Broca-like and Wernicke-like adaptation localizes to different decoder depths in three architectures. **a,** Human and Qwen adapted-model responses in domain-specific syndrome–impairment spaces. Points show individual responses, circles and triangles human and model centroids, and ellipses 1-s.d. covariance regions. Macro-F1 reports classification by human-trained domain classifiers. **b-d,** Broca–Wernicke contrast in adaptation-update localization across decoder layers and seven projection types in Qwen (**b**), Phi (**c**) and Ministral (**d**). Matrix means of the global top-5% absolute updates were min–max scaled within each adaptation before subtraction; positive values favour Broca and negative values Wernicke. Colour scales differ between panels.

**a** Human and lesioned-model linguistic profiles across languages

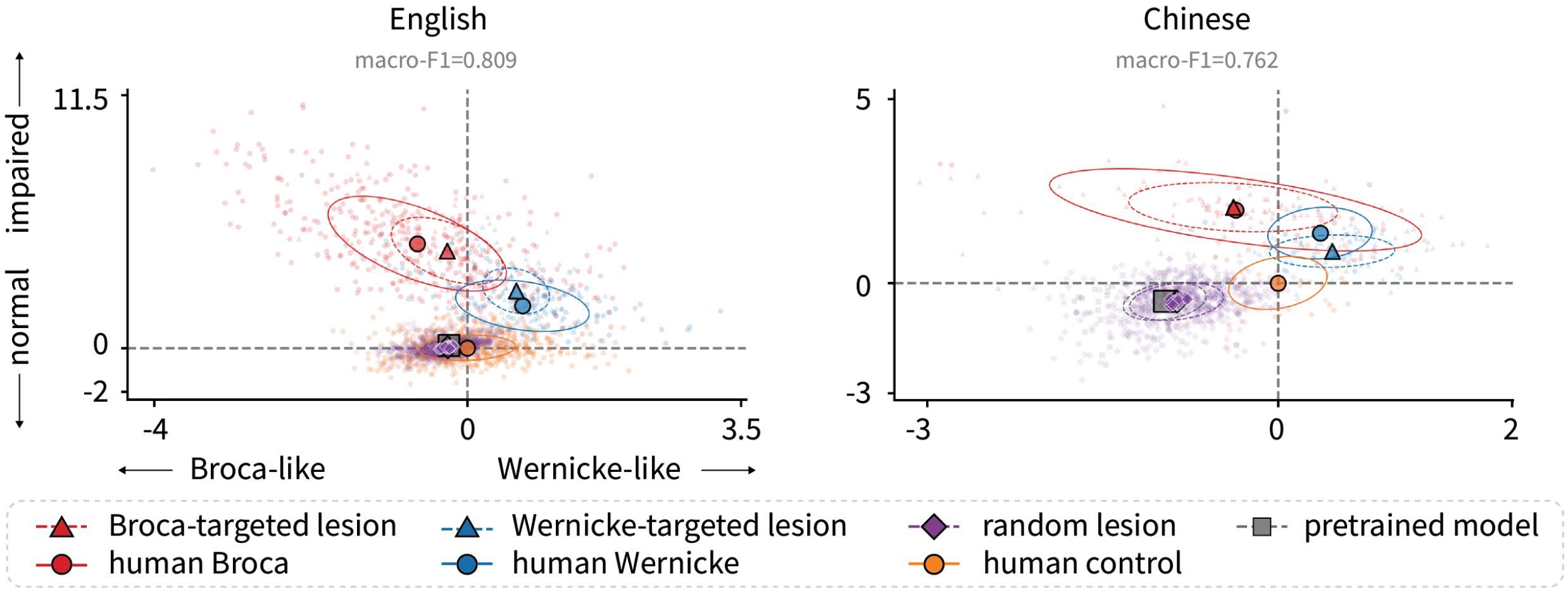

**b** Representative outputs from lesioned models

| type | English | Chinese |
| --- | --- | --- |
| Broca | The top is in the um branches cat in the tree. Um. Well It's the moments above that divided. And calmly a scenes trunks no a activities do with their ladder. Because um they um. What is the branches Cat. 's. Um 's. The hm branches. No it's left. As I perched as I. My top not good for. Tied. So. | 这是一张上部右几和几条。更多下像是。这是两双梯子绳索。裤脚提拉出。橫面三个人有几个皮鞋呢。有有裤子头像。前面都与之相比比。嗯对了仍是地面猫咪。猫是右。分离。木然以上这些。我我右边。前。儿童。 |
| Wernicke | The tree is playing dog's. He breaks the man and his cat. The hand road is still standing and does not fall to the ground. There is no ladder sky in the fire. The girl leaves is up and walking. He is not near the truku's. The air shoes is in the top hands' of the green. A side is inside the leaf's. This is the boy's noise and can see the windu's. Again he is not hurt and fine. The word is back up and ready to go. The face line is calling him dad. It is not raining at all. And the shape's has a fun day. Everything is back in place. The hat is back where it started. | 嗯有一树在的这猫人。是梯的一天。还是有风的那手。有小风的小风。你看你这只狗子有没有空。如果没有就飞一个到这边来。中间的人我刚才没有照应到你这里来。你的帽子说他是一条叶子。还有个灯呢。最后才有的线。现在我们把最尾给调出来。你会发现他们全部都乱了。需要重新排列吗？我帮你重新排列。这就是你想要的形状。很简单吧。你是不是觉得还有一点点难看呢？放心它很快乐。你再仔细一点你就看到了。还有一个梯子的东西。这就是所有的事宜。 |
| random | The image is a black-and-white illustration divided into two sections. In the upper section: - A man is sitting on a tree branch with his legs dangling. - A cat is perched on another branch above him, looking down at the scene below. - The ground shows a child reaching up towards something out of frame, possibly trying to help or interact with the cat. - There is also a dog standing near the base of the tree, seemingly curious about the situation. In the lower section: - Two firefighters are working together to rescue someone from the tree. They are using ladders and equipment. - Another person, likely a woman, is holding onto one of the ladders, assisting in the rescue effort. | 这幅黑白插画描绘了三个场景：上半部分是一棵树的树枝，一只猫坐在上面休息；中间是一个女孩在树下玩耍，旁边有一辆三轮车和一把梯子；下半部分是两个消防员正在救助一个被困的人，周围有其他救援人员和一辆消防车。整个画面充满了生活气息和紧张感。 |

**Fig. 4.** Targeted perturbation of 5% of weights induces syndrome-specific profiles. **a,** Human and Qwen responses in the syndrome–impairment space for English (11 measures) and Chinese (five measures selected on the same model outputs; exploratory). Circles show human centroids, triangles targeted-lesion centroids, squares pretrained centroids and diamonds random-lesion centroids; the large diamond is the pooled random-lesion mean and small diamonds show individual masks. Ellipses indicate 1-s.d. covariance regions. Macro-F1 values average 40 intended-profile evaluations. **b,** Representative English and Chinese outputs from Broca-targeted, Wernicke-targeted and random-lesion Qwen models.

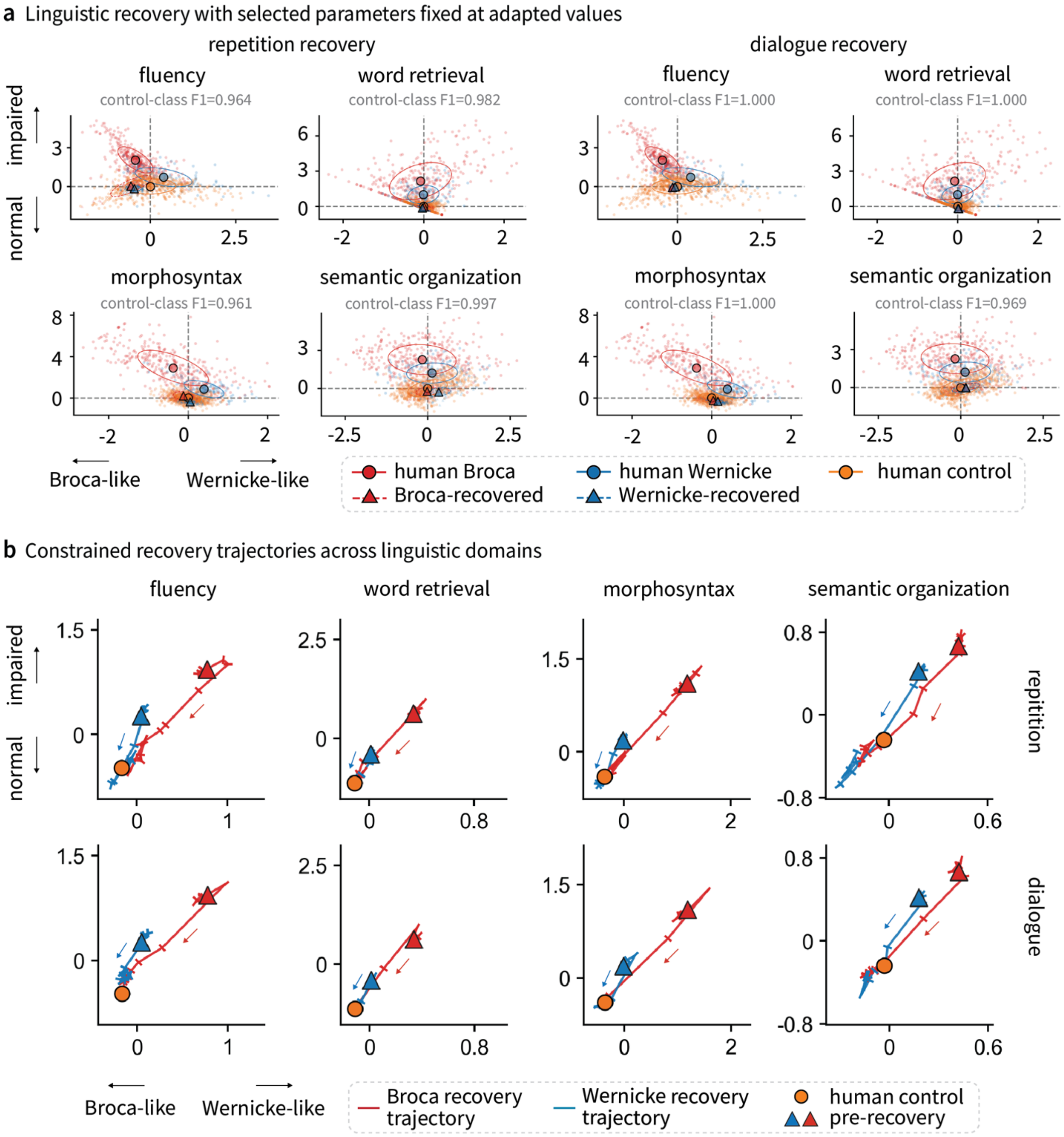

**Fig. 5.** Picture description recovers in Qwen while selected weights remain fixed. **a,** Recovered Broca- and Wernicke-origin models in four human-derived syndrome–impairment spaces after repetition or dialogue training. Points show human responses, circles human centroids, triangles recovered-model centroids and ellipses 1-s.d. covariance regions; control-class F1 summarizes control-like classification. **b,** Recovery trajectories in the same spaces. Red and blue paths trace Broca-origin and Wernicke-origin models, arrows indicate the direction of training, triangles mark pre-recovery centroids and orange circles the human control centroid.

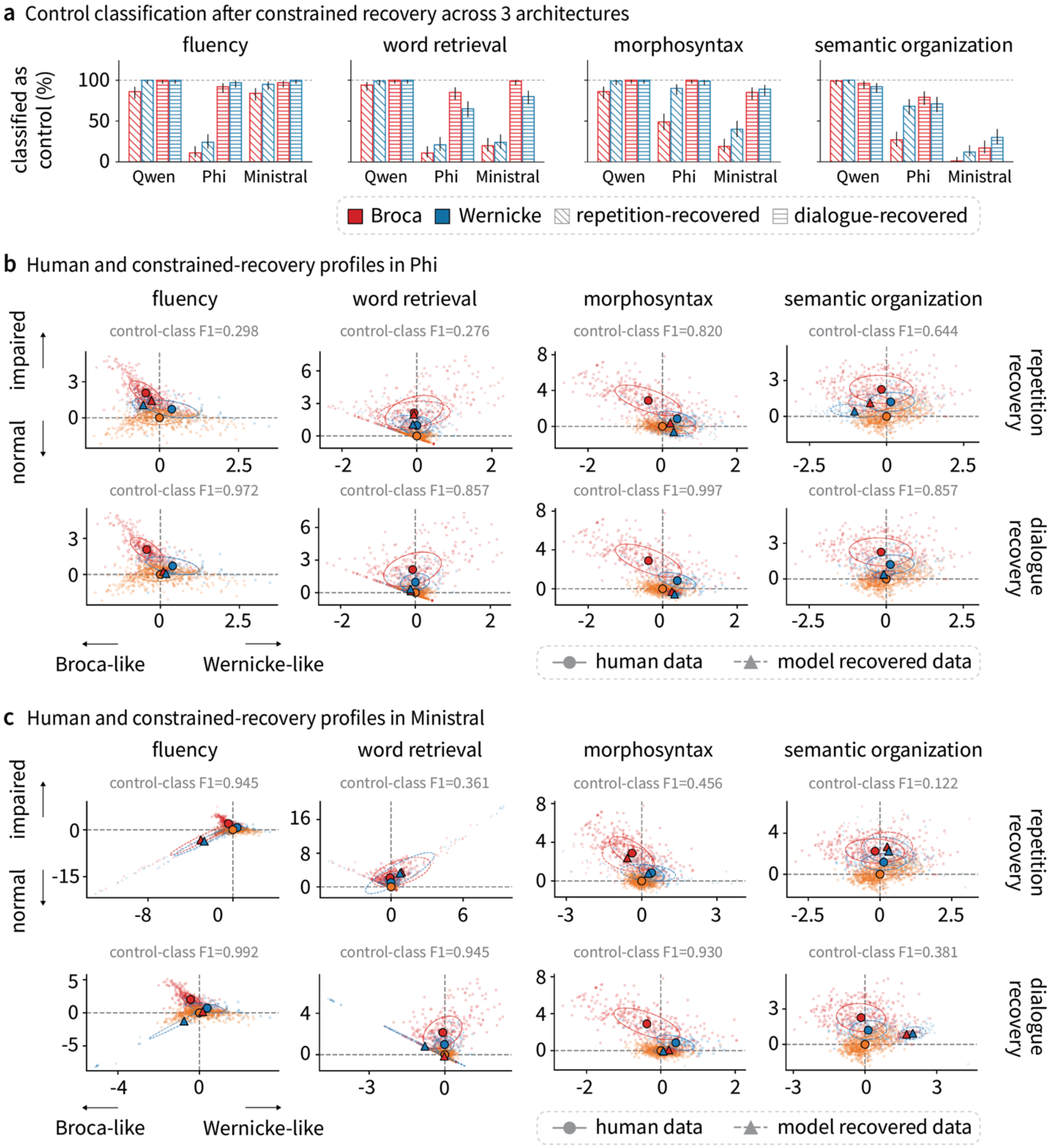

**Fig. 6.** Transfer depends on the training task and the architecture. **a,** Percentage of responses classified as control after constrained recovery, shown separately for Broca- and Wernicke-origin models for each architecture, training task and linguistic domain. Error bars indicate 95% Wilson binomial confidence intervals based on 100 responses per origin and condition. Panels b and c report control-class F1 pooled across the two adaptation origins; these F1 scores are distinct from the percentages in a. **b,** Phi and **c,** Ministral responses after constrained repetition and dialogue recovery, plotted as in Fig. 5a. In **b**, the vertical axis indexes impairment and the horizontal axis the Broca-like to Wernicke-like dimension, as in **c**.

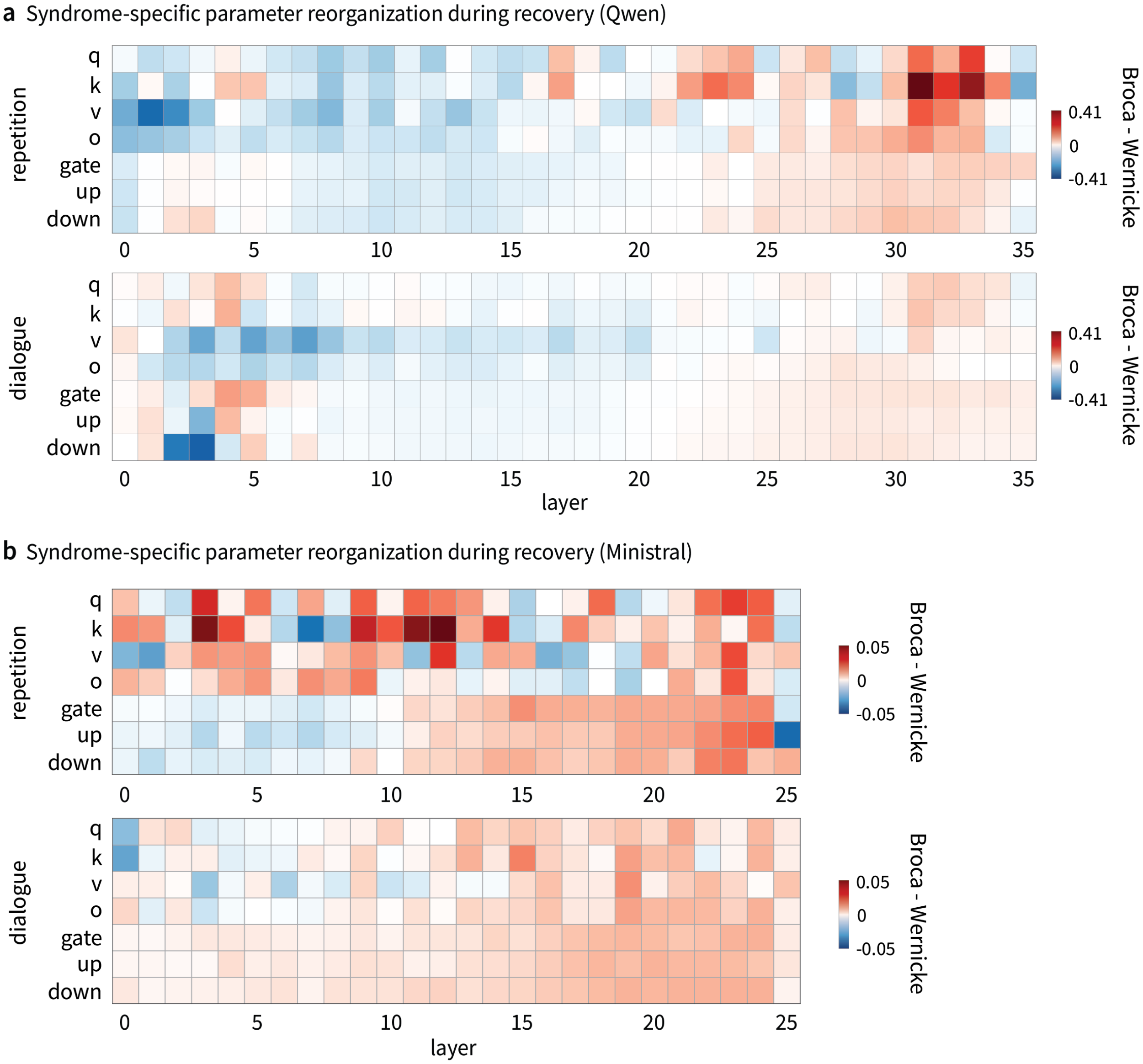

**Fig. 7.** Recovery updates concentrate at different decoder depths for Broca-origin and Wernicke-origin models. Broca–Wernicke differences in recovery-update enrichment across decoder layers and seven projection types after constrained repetition and dialogue training in **a,** Qwen and **b,** Ministral. Positive values indicate greater relative enrichment for the Broca-origin model and negative values for the Wernicke-origin model. Colour scales differ between panels.

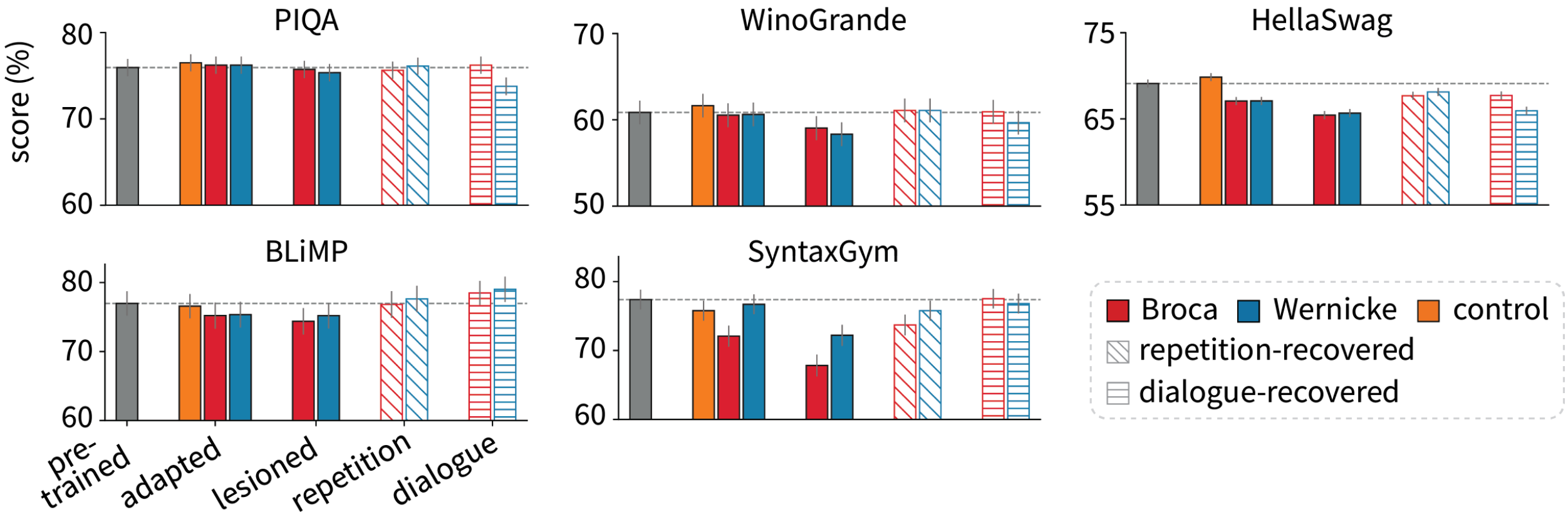

**Fig. 8.** General language benchmarks across adaptation, lesioning and recovery in Qwen. PIQA, WinoGrande, HellaSwag, BLiMP and SyntaxGym performance for pretrained, adapted, targeted-lesion and recovered checkpoints. Dashed lines indicate pretrained performance; error bars show one standard error.

# Supplementary Information

**Supplementary Table 1.** Demographic and language characteristics of the English AphasiaBank dataset. Age and participant-level mean sentence length are reported as mean ± s.d.; sex indicates the number of female participants. Sentence length was first averaged within participant across responses before computing group statistics. Multiple responses per participant were retained for response-level analyses.

| | Control | Broca | Wernicke |
| --- | --- | --- | --- |
| Participant counts | 287 | 94 | 33 |
| Mean age (years) | 53.0 ± 19.4 | 57.4 ± 12.4 | 67.3 ± 11.5 |
| Sex distribution (female) | 178 | 33 | 9 |
| Number of responses | 960 | 360 | 123 |
| Mean sentence length (words) | 10.29 ± 2.27 | 4.63 ± 1.82 | 7.19 ± 2.21 |

**Supplementary Table 2.** Linguistic measures used to characterize human and model language profiles. Measures are grouped into four domains and were applied consistently to human, synthetic and model-generated responses.

| Domain | Measure | Operational definition | Higher values indicate |
| --- | --- | --- | --- |
| **Fluency** | **Word count** | Total lexical tokens per response. | Greater language output |
| | **Mean sentence length** | Mean lexical tokens per utterance. | Longer utterances |
| | **Hesitation-marker ratio** | Filled pauses / total lexical tokens. | Greater hesitation |
| **Word retrieval** | **MATTR** | Moving-average type-token ratio, 10-token window; full-response TTR if <10 tokens. | Greater lexical diversity |
| | **Immediate-repeat ratio** | Immediately repeated tokens / total lexical tokens, within utterance. | Greater immediate repetition |
| **Morphosyntax** | **Function-word ratio** | Function words / total lexical tokens. | Greater function-word use |
| | **POS-trigram surprisal** | Mean $-\log_2 P(POS_i \mid POS_{i-2}, POS_{i-1})$, excluding hesitations. | Less predictable local grammatical sequences |
| | **Verbless-utterance ratio** | Utterances without a finite verbal tag / parsed utterances. | Greater structural reduction |
| **Semantic organization** | **Ordered content-word CLIP score** | 100 × image–content-word cosine similarity, clipped to [0,100]. | Stronger image-language correspondence |
| | **Global coherence** | Mean pairwise cosine similarity among distinct retained sentence embeddings; ≥2 retained sentences required. | Greater within-response semantic coherence |
| | **Idea density** | Proposition-related POS tokens / total lexical tokens. | Greater propositional information density |

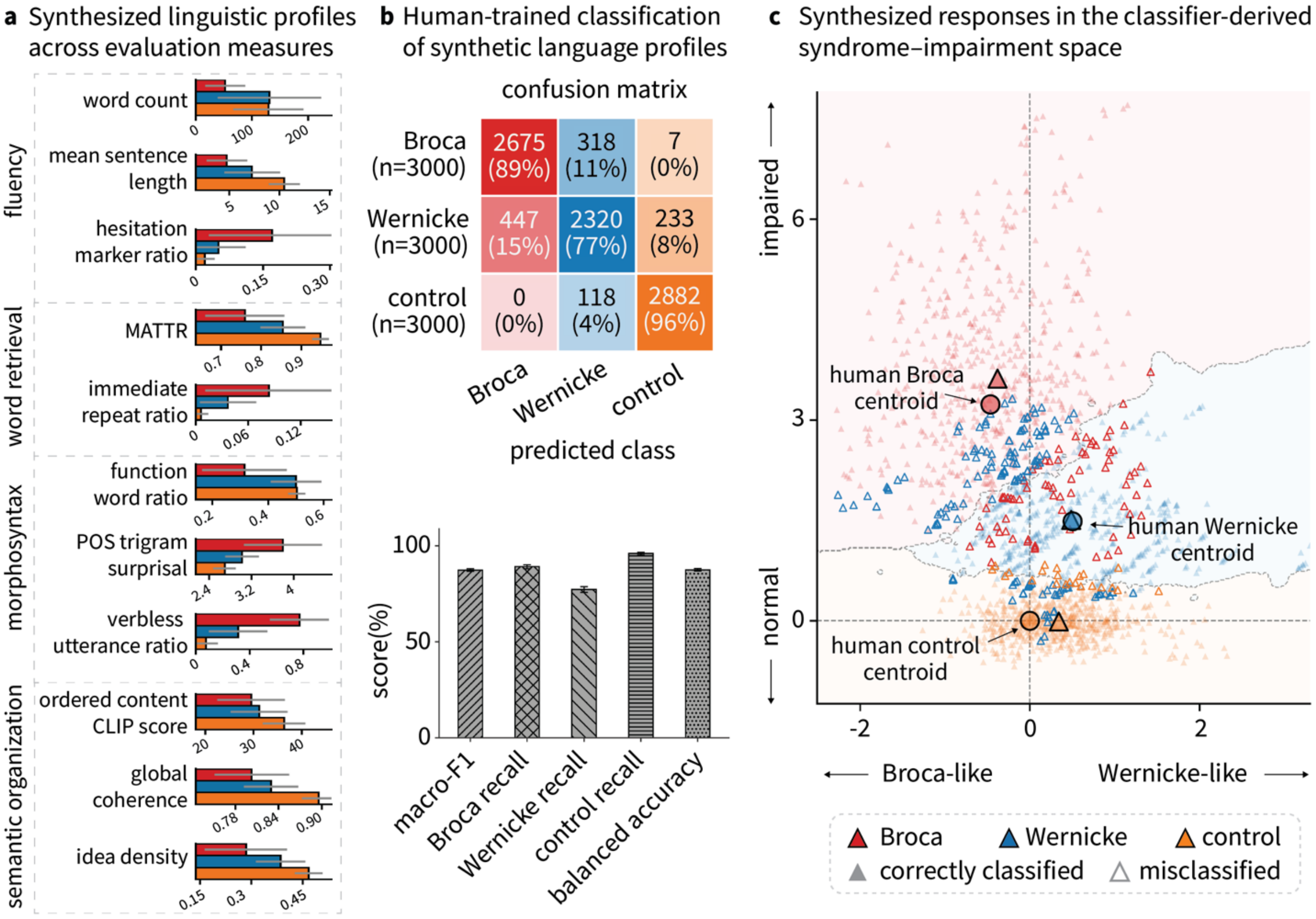

**Supplementary Fig. 1.** Synthetic picture descriptions reproduce human-derived multidimensional aphasia profiles. **a,** Synthetic Broca-like, Wernicke-like and control profiles across 11 linguistic measures (mean ± s.d.). **b,** Classification of 9,000 synthetic responses by the human-trained multinomial classifier without refitting. The confusion matrix shows counts and row percentages; lower bars show macro-F1, class-specific recall and balanced accuracy with 95% image-paired bootstrap intervals. **c,** Synthetic responses projected into the human-derived syndrome–impairment space. Triangles show individual responses and synthetic centroids, circles human centroids, and background regions visualize human out-of-fold assignments. All transformations were estimated exclusively from human data.

**Supplementary Table 3.** Centroid-distance comparison between synthetic and human language profiles. In each domain-specific syndrome–impairment space, the synthetic centroid was compared with the matched and nearest non-matching human centroids.

| Domain | Synthetic group | Distance to matched human group [95% CI] | Nearest other human group | Distance to nearest other human group [95% CI] | Matched − nearest other [95% CI] | FDR-adjusted $p$ |
| --- | --- | --- | --- | --- | --- | --- |
| Fluency | Broca | 0.173 [0.025, 0.381] | Wernicke | 1.740 [1.458, 2.027] | −1.567 [−1.890, −1.227] | <0.001 |
| | Wernicke | 0.003 [0.024, 0.339] | control | 0.810 [0.759, 0.865] | −0.807 [−0.800, −0.467] | <0.001 |
| | control | 0.155 [0.089, 0.224] | Wernicke | 0.850 [0.673, 1.064] | −0.696 [−0.914, −0.502] | <0.001 |

| Domain | Synthetic group | Distance to matched human group [95% CI] | Nearest other human group | Distance to nearest other human group [95% CI] | Matched − nearest other [95% CI] | FDR-adjusted $p$ |
|---|---|---|---|---|---|---|
| Word retrieval | Broca | 0.313 [0.091, 0.582] | Wernicke | 1.426 [1.184, 1.655] | −1.114 [−1.427, −0.754] | <0.001 |
| | Wernicke | 0.019 [0.017, 0.268] | control | 0.997 [0.962, 1.032] | −0.978 [−0.990, −0.727] | <0.001 |
| | control | 0.274 [0.253, 0.298] | Wernicke | 1.202 [0.995, 1.427] | −0.927 [−1.152, −0.720] | <0.001 |
| Morphosyntax | Broca | 0.417 [0.137, 0.779] | Wernicke | 2.574 [2.328, 2.792] | −2.157 [−2.507, −1.738] | <0.001 |
| | Wernicke | 0.026 [0.017, 0.270] | control | 0.960 [0.920, 0.999] | −0.934 [−0.953, −0.690] | <0.001 |
| | control | 0.063 [0.035, 0.096] | Wernicke | 0.875 [0.715, 1.069] | −0.813 [−1.006, −0.649] | <0.001 |
| Semantic organization | Broca | 0.129 [0.043, 0.311] | Wernicke | 1.064 [0.891, 1.255] | −0.935 [−1.130, −0.675] | <0.001 |
| | Wernicke | 0.023 [0.022, 0.257] | Broca | 1.124 [0.925, 1.328] | −1.101 [−1.237, −0.771] | <0.001 |
| | control | 0.381 [0.335, 0.427] | Wernicke | 1.577 [1.394, 1.751] | −1.196 [−1.375, −1.015] | <0.001 |

**a** Linguistic profiles of aphasia-adapted models

**b** Layer-wise relative parameter changes in decoder submodules after adaptation

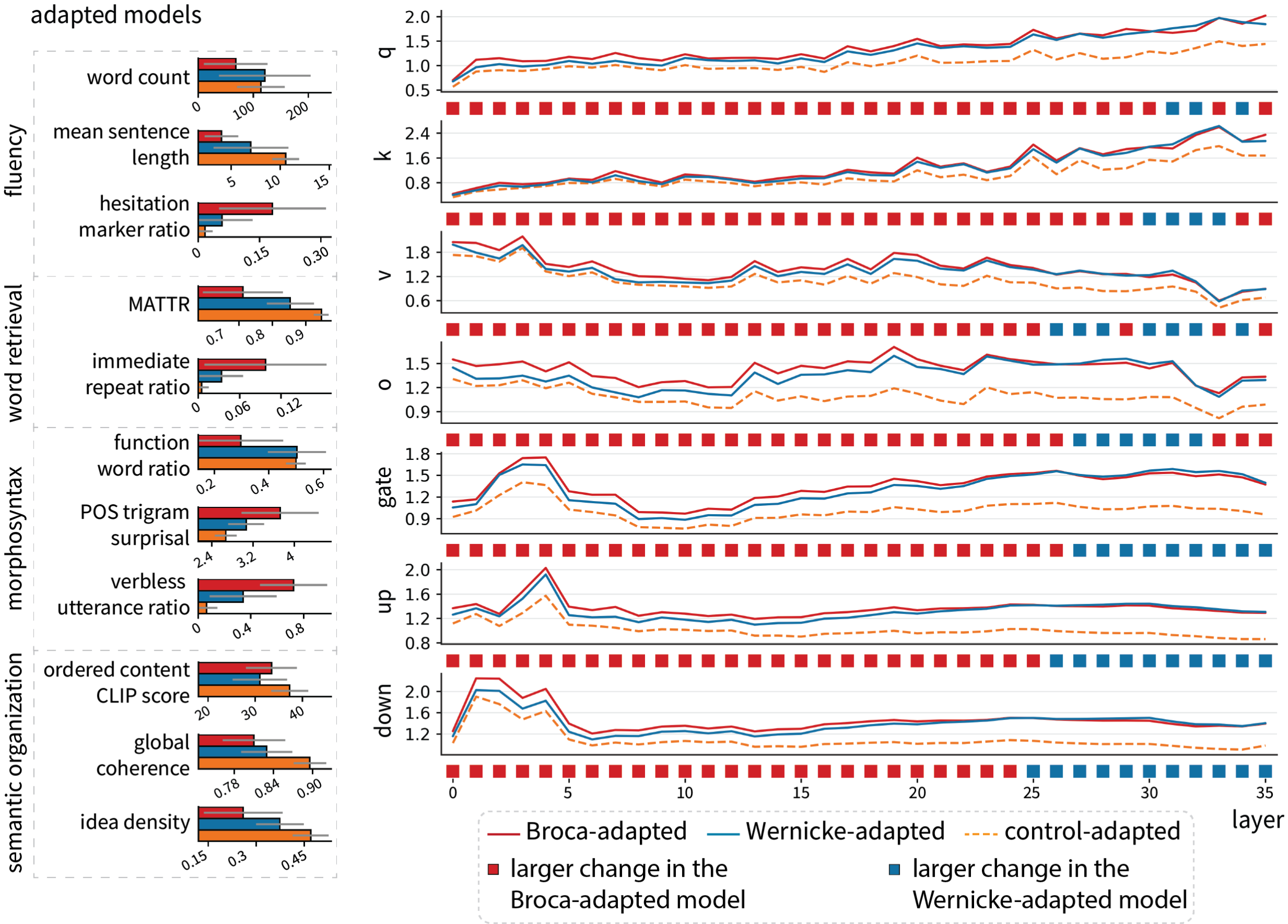

**c** Representative outputs from human participants and aphasia-adapted models

| | human | model |
|---|---|---|
| control | Here we have the story of a cat that decided to go up the tree. And the young girl was upset because the cat's stuck there or enjoying the branch. It's hard to say which. And she calls the neighbor who gets a ladder and climbs up the tree. But then another neighbor dog comes and barks and helps knock the ladder down uh and is keeping the neighbor up the tree. Uh the young girl had been riding her tricycle. But now another neighbor decided we better have more help. So the fire department was called. They've arrived on the scene. And they are getting their ladder in order to rescue both the neighbor and the cat and make everybody happy. | Well, um, there's a tree in the middle of the picture. On one branch, there's a man sitting and holding onto another branch, looking worried. Below him, a cat is lounging on the branch. To the left of the tree, a girl is standing and waving her arms, trying to reach something. In front of her, there's a tricycle. On the right side of the tree, two firefighters are carrying a ladder towards the tree, presumably to rescue the cat. There's also a fire truck parked further back, near the edge of the picture. The ground around them has a few scattered leaves and a small ladder lying on the ground. And uh, that's pretty much the scene. What do you think? |
| Broca | What the the truck. What the fireman or what the fireman. And a ladder. And uh what the. What um what uh dog and. What um three tree um three tree? Three tree um three tree? Three tree. And um yeah. | Uh uh sitting. Well And it's. What's that Oops. Uh hanging hanging. And I. Um uh person. Uh uh ladder. And that is um. What's that Oops. A person. And. What's that Oops. A cat. And that is um. What's that Um. |
| Wernicke | Mm. It is a uh uh big big with a real base. And a. Um a guy was up there and. And he a big girl girl. A kitty was out in the. And a work bird stead stood on of the other peel. And uh a young girl was wrapping riding a uh a toy car bicycle. And yet were on the ground. And they had fun fire engine. And they came and played taking taking him down. And hates. Everything. | Well there's a tree. It looks like this dog is trying to get this cat out. He's he's trying to help him. Um I think he might be able to get the fireman out. Or at least get the ladder out. The firetruck is trying to help him too. Uh so it looks like two people are trying to get this this thingy out. I don't know what it is. But they're trying to get it out of the the thingy. |

**Supplementary Fig. 2.** Fine-tuning induces distinct aphasia-like linguistic profiles and parameter changes. **a,** Linguistic profiles of Broca-, Wernicke- and control-adapted models across 11 evaluation measures. Bars show means and error bars indicate one standard deviation. **b,** Relative Frobenius-norm change (%) for each decoder projection across the 36 layers after Broca-like, Wernicke-like and control-like adaptation. The vertical axes report the Frobenius norm of the weight change as a percentage of the corresponding pretrained matrix norm. Coloured tiles indicate

which aphasia adaptation produced the larger relative norm change at each layer. **c,** Representative human and adapted-model picture descriptions for control, Broca and Wernicke profiles.

**Supplementary Table 4.** Centroid-distance comparison between fine-tuned model outputs in Qwen, Phi and Ministral and human language profiles. In each domain-specific syndrome–impairment space, the centroid of fine-tuned models was compared with the matched and nearest non-matching human centroids. Intervals are 95% percentile bootstrap intervals (5,000 draws); p values are FDR-adjusted within each architecture across 12 comparisons. Qwen and Phi use retained projected samples; Ministral uses all 100 outputs per condition and untrimmed human references.

**Qwen**

| Domain | Model group | Distance to matched human group [95% CI] | Nearest other human group | Distance to nearest other human group [95% CI] | Matched − nearest other [95% CI] | FDR-adjusted $p$ |
| --- | --- | --- | --- | --- | --- | --- |
| Fluency | Broca | 0.370 [0.203, 0.620] | Wernicke | 1.815 [1.477, 2.150] | −1.446 [−1.753, −1.110] | <0.001 |
| | Wernicke | 0.170 [0.039, 0.490] | control | 0.912 [0.800, 1.033] | −0.742 [−0.896, −0.422] | <0.001 |
| | control | 0.105 [0.049, 0.201] | Wernicke | 0.911 [0.741, 1.116] | −0.806 [−0.994, −0.611] | <0.001 |
| Word retrieval | Broca | 0.801 [0.380, 1.247] | Wernicke | 1.951 [1.552, 2.372] | −1.150 [−1.507, −0.807] | <0.001 |
| | Wernicke | 0.061 [0.023, 0.347] | control | 0.927 [0.789, 1.068] | −0.867 [−0.972, −0.506] | <0.001 |
| | control | 0.257 [0.206, 0.309] | Wernicke | 1.206 [0.989, 1.439] | −0.949 [−1.172, −0.736] | <0.001 |
| Morphosyntax | Broca | 0.373 [0.070, 0.876] | Wernicke | 2.543 [2.132, 2.936] | −2.170 [−2.528, −1.726] | <0.001 |
| | Wernicke | 0.157 [0.041, 0.450] | control | 1.091 [0.947, 1.254] | −0.935 [−1.060, −0.708] | <0.001 |
| | control | 0.032 [0.009, 0.110] | Wernicke | 0.923 [0.762, 1.128] | −0.891 [−1.083, −0.692] | <0.001 |
| Semantic organization | Broca | 0.670 [0.487, 0.885] | Wernicke | 1.247 [0.962, 1.545] | −0.577 [−0.848, −0.264] | <0.001 |
| | Wernicke | 0.061 [0.029, 0.350] | Broca | 1.043 [0.797, 1.289] | −0.982 [−1.184, −0.550] | <0.001 |
| | control | 0.461 [0.351, 0.573] | Wernicke | 1.668 [1.469, 1.867] | −1.207 [−1.382, −1.023] | <0.001 |

**Supplementary Table 4 (continued). Phi**

| Domain | Model group | Distance to matched human group [95% CI] | Nearest other human group | Distance to nearest other human group [95% CI] | Matched − nearest other [95% CI] | FDR-adjusted $p$ |
| --- | --- | --- | --- | --- | --- | --- |
| Fluency | Broca | 0.716 [0.396, 1.033] | Wernicke | 2.278 [1.915, 2.645] | −1.563 [−1.913, −1.214] | <0.001 |
| | Wernicke | 0.493 [0.207, 0.820] | Control | 0.982 [0.859, 1.112] | −0.489 [−0.761, −0.179] | 0.001 |
| | Control | 0.165 [0.069, 0.291] | Wernicke | 0.919 [0.753, 1.120] | −0.755 [−0.952, −0.565] | <0.001 |

| Domain | Model group | Distance to matched human group [95% CI] | Nearest other human group | Distance to nearest other human group [95% CI] | Matched − nearest other [95% CI] | FDR-adjusted $p$ |
|---|---|---|---|---|---|---|
| Word retrieval | Broca | 0.991 [0.604, 1.425] | Wernicke | 2.149 [1.766, 2.549] | −1.159 [−1.485, −0.815] | <0.001 |
| | Wernicke | 0.011 [0.023, 0.321] | Control | 0.992 [0.835, 1.155] | −0.981 [−1.042, −0.606] | <0.001 |
| | Control | 0.222 [0.177, 0.270] | Wernicke | 1.157 [0.953, 1.397] | −0.935 [−1.174, −0.731] | <0.001 |
| Morphosyntax | Broca | 0.697 [0.201, 1.189] | Wernicke | 2.876 [2.453, 3.273] | −2.179 [−2.582, −1.725] | <0.001 |
| | Wernicke | 0.123 [0.038, 0.417] | Control | 1.061 [0.903, 1.237] | −0.938 [−1.043, −0.682] | <0.001 |
| | Control | 0.094 [0.041, 0.167] | Wernicke | 0.888 [0.715, 1.106] | −0.794 [−1.016, −0.591] | <0.001 |
| Semantic organization | Broca | 0.522 [0.340, 0.750] | Wernicke | 1.157 [0.877, 1.458] | −0.634 [−0.915, −0.302] | <0.001 |
| | Wernicke | 0.205 [0.060, 0.467] | Broca | 1.043 [0.787, 1.312] | −0.839 [−1.120, −0.438] | <0.001 |
| | Control | 0.250 [0.131, 0.379] | Wernicke | 1.446 [1.242, 1.658] | −1.196 [−1.381, −1.012] | <0.001 |

**Supplementary Table 4 (continued). Ministral**

| Domain | Model group | Distance to matched human group [95% CI] | Nearest other human group | Distance to nearest other human group [95% CI] | Matched − nearest other [95% CI] | FDR-adjusted $p$ |
|---|---|---|---|---|---|---|
| Fluency | Broca | 0.609 [0.300, 0.934] | Wernicke | 2.259 [1.862, 2.665] | −1.650 [−2.054, −1.271] | <0.001 |
| | Wernicke | 0.430 [0.131, 0.815] | Control | 0.889 [0.765, 1.023] | −0.460 [−0.768, −0.080] | 0.010 |
| | Control | 0.337 [0.232, 0.453] | Wernicke | 0.897 [0.698, 1.149] | −0.560 [−0.824, −0.348] | <0.001 |
| Word retrieval | Broca | 0.573 [0.165, 1.012] | Wernicke | 1.733 [1.320, 2.154] | −1.160 [−1.541, −0.768] | <0.001 |
| | Wernicke | 0.156 [0.031, 0.466] | Control | 0.879 [0.733, 1.029] | −0.722 [−0.928, −0.336] | <0.001 |
| | Control | 0.502 [0.455, 0.548] | Wernicke | 1.447 [1.208, 1.716] | −0.946 [−1.212, −0.714] | <0.001 |
| Morphosyntax | Broca | 0.395 [0.078, 0.850] | Wernicke | 2.482 [2.074, 2.864] | −2.087 [−2.487, −1.612] | <0.001 |
| | Wernicke | 0.218 [0.111, 0.527] | Control | 1.068 [0.937, 1.217] | −0.850 [−0.989, −0.483] | <0.001 |
| | Control | 0.158 [0.090, 0.233] | Wernicke | 0.901 [0.740, 1.136] | −0.743 [−0.996, −0.559] | <0.001 |
| Semantic organization | Broca | 0.279 [0.094, 0.551] | Wernicke | 0.867 [0.601, 1.158] | −0.588 [−0.962, −0.125] | 0.008 |
| | Wernicke | 0.301 [0.106, 0.549] | Control | 1.191 [1.059, 1.326] | −0.891 [−1.110, −0.614] | <0.001 |
| | Control | 0.212 [0.133, 0.307] | Wernicke | 1.378 [1.173, 1.591] | −1.167 [−1.363, −0.949] | <0.001 |

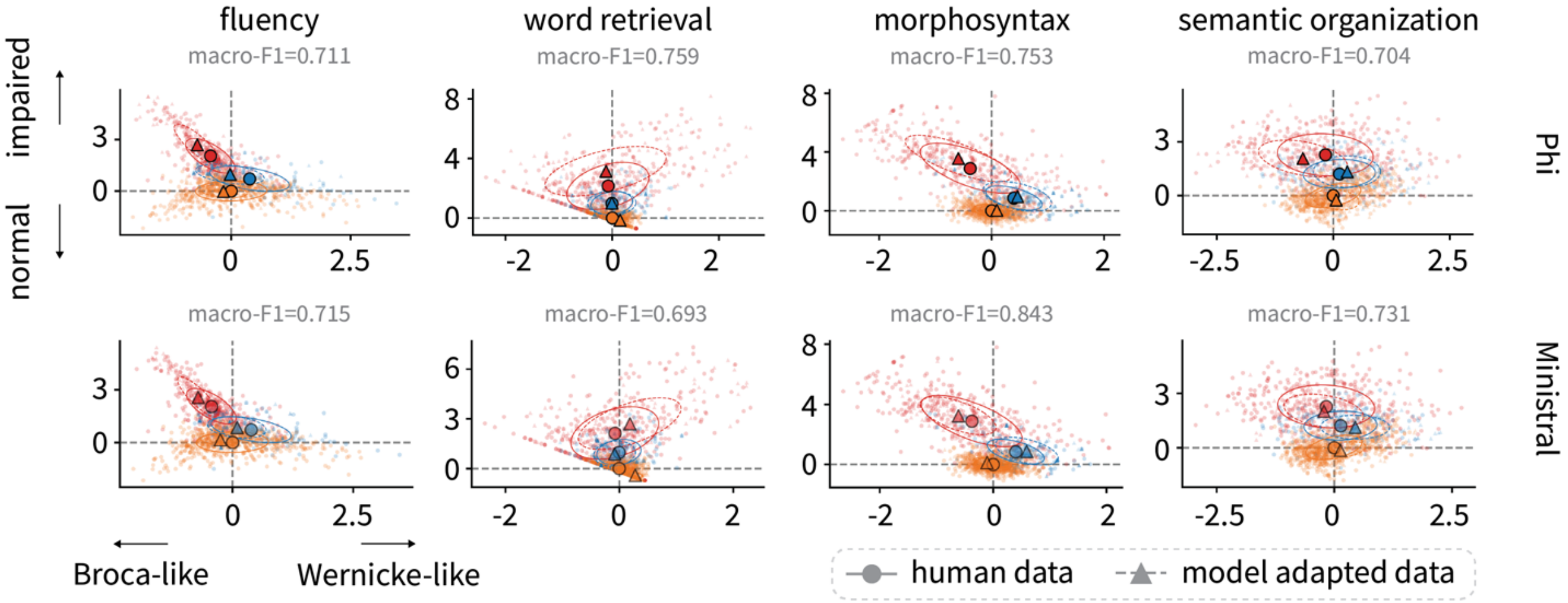

**Supplementary Fig. 3.** Adaptation profiles in Phi and Ministral. **Top row,** Human and aphasia-adapted Phi model responses in four domain-specific syndrome–impairment spaces. **Bottom row,** The same for Ministral. Circles and triangles indicate human and model centroids, ellipses show 1-s.d. covariance regions, and macro-F1 reports classification of adapted-model outputs by human-trained domain classifiers.

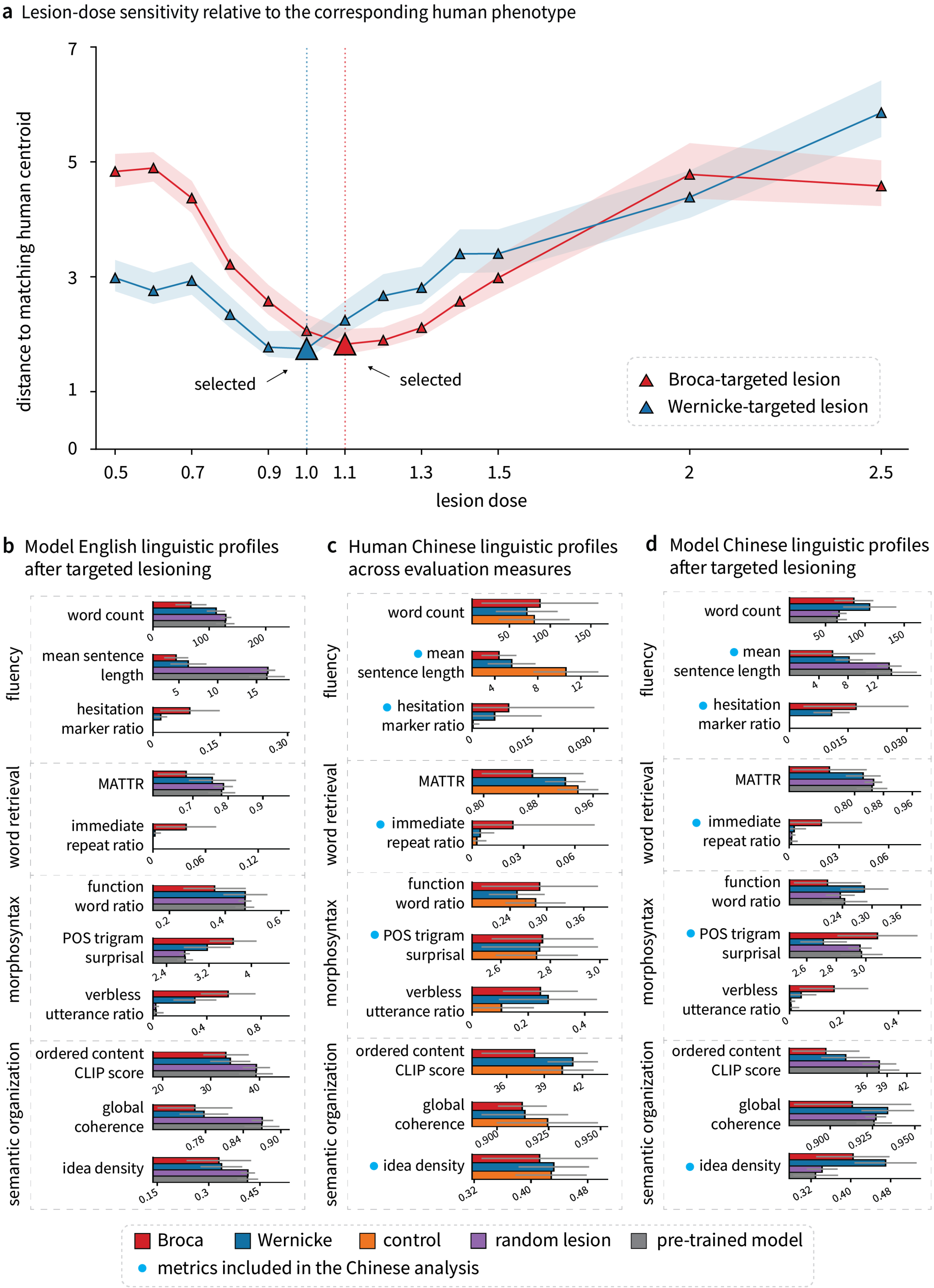

a Lesion-dose sensitivity relative to the corresponding human phenotype
distance to matching human centroid
7
5
3
1
0
0.5 0.7 0.9 1.0 1.1 1.3 1.5 2 2.5
lesion dose
selected
selected
Broca-targeted lesion
Wernicke-targeted lesion

b Model English linguistic profiles after targeted lesioning
fluency
word count
0 100 200
mean sentence length
5 10 15
hesitation marker ratio
0 0.15 0.30
word retrieval
MATTR
0.7 0.8 0.9
immediate repeat ratio
0 0.06 0.12
morphosyntax
function word ratio
0.2 0.4 0.6
POS trigram surprisal
2.4 3.2 4
verbless utterance ratio
0 0.4 0.8
semantic organization
ordered content CLIP score
20 30 40
global coherence
0.78 0.84 0.90
idea density
0.15 0.3 0.45

c Human Chinese linguistic profiles across evaluation measures
fluency
word count
50 100 150
● mean sentence length
4 8 12
● hesitation marker ratio
0 0.015 0.030
word retrieval
MATTR
0.80 0.88 0.96
● immediate repeat ratio
0 0.03 0.06
morphosyntax
function word ratio
0.24 0.30 0.36
● POS trigram surprisal
2.6 2.8 3.0
verbless utterance ratio
0 0.2 0.4
semantic organization
ordered content CLIP score
36 39 42
global coherence
0.900 0.925 0.950
● idea density
0.32 0.40 0.48

d Model Chinese linguistic profiles after targeted lesioning
fluency
word count
50 100 150
● mean sentence length
4 8 12
● hesitation marker ratio
0 0.015 0.030
word retrieval
MATTR
0.80 0.88 0.96
● immediate repeat ratio
0 0.03 0.06
morphosyntax
function word ratio
0.24 0.30 0.36
● POS trigram surprisal
2.6 2.8 3.0
verbless utterance ratio
0 0.2 0.4
semantic organization
ordered content CLIP score
36 39 42
global coherence
0.900 0.925 0.950
● idea density
0.32 0.40 0.48

Broca
Wernicke
control
random lesion
pre-trained model
● metrics included in the Chinese analysis

**Supplementary Fig. 4.** Lesion-dose selection and linguistic effects of targeted parameter perturbations in English and Chinese. **a,** Sensitivity of targeted-lesion behaviour to lesion dose. For each candidate dose, distances were calculated between untrimmed centroids in the full human-standardized 11-measure space. Smaller values indicate greater correspondence with the targeted syndrome. Large symbols and vertical dotted lines indicate Broca dose 1.1 and Wernicke dose 1.0, selected on 150 development images. Shading shows pointwise 95% percentile intervals from 10,000 paired-image and participant-cluster bootstrap draws, with human preprocessing re-estimated. **b,** English linguistic profiles of Broca-targeted, Wernicke-targeted, random-lesion and pretrained models. **c,** Chinese human profiles; blue dots mark the five measures used for cross-language evaluation. **d,** Chinese model profiles using the fixed English-derived masks and doses. Random-lesion values in **b** and **d** are image-wise means across 20 masks × 2 norm-matching conditions. Bars show means ±1 s.d.

**Supplementary Table 5.** Demographic and language characteristics of the Chinese Aphasia dataset. Age and mean sentence length are presented as mean ± 1 s.d.

| | Control | Broca | Wernicke |
| --- | --- | --- | --- |
| Participant counts | 43 | 16 | 11 |
| Mean age (years) | 49.3 ± 10.7 | 48.9 ± 10.1 | 47.4 ± 8.7 |
| Sex distribution (female) | 21 | 4 | 5 |
| Mean sentence length (words) | 10.62 ± 3.03 | 4.38 ± 1.63 | 5.57 ± 2.22 |

**Supplementary Table 6.** Centroid-distance comparisons following targeted lesioning in English and Chinese. Distances were computed in human-derived syndrome–impairment spaces using 11 English measures and a five-measure Chinese representation. Targeted outputs were compared with matched human aphasia groups, and random-lesion and pretrained outputs with controls. One-sided bootstrap p values were FDR-adjusted across language-by-model-group tests. CIs are 95% percentile intervals conditional on the fixed axes and sample.

| Language | Model group | Distance to matched human group [95% CI] | Nearest other human group | Distance to nearest other human group [95% CI] | Matched − nearest other [95% CI] | FDR-adjusted $p$ |
| --- | --- | --- | --- | --- | --- | --- |
| English | Broca-targeted | 0.503 [0.195, 1.046] | Wernicke | 2.677 [2.225, 3.133] | −2.174 [−2.810, −1.363] | <0.001 |
| | Wernicke-targeted | 0.681 [0.304, 1.071] | Broca | 2.493 [2.015, 2.993] | −1.812 [−2.481, −1.140] | <0.001 |
| | Random lesion | 0.251 [0.194, 0.310] | Wernicke | 2.106 [1.838, 2.385] | −1.856 [−2.134, −1.577] | <0.001 |
| | Pretrained model | 0.258 [0.187, 0.341] | Wernicke | 2.040 [1.756, 2.323] | −1.782 [−2.070, −1.492] | <0.001 |
| Chinese | Broca-targeted | 0.077 [0.072, 0.987] | Wernicke | 1.025 [0.694, 1.394] | −0.947 [−1.143, 0.035] | 0.032 |
| | Wernicke-targeted | 0.500 [0.145, 0.909] | control | 0.981 [0.757, 1.216] | −0.481 [−0.915, −0.005] | 0.026 |
| | Random lesion | 1.001 [0.836, 1.174] | Wernicke | 2.226 [1.880, 2.613] | −1.225 [−1.637, −0.836] | <0.001 |

| Language | Model group | Distance to matched human group [95% CI] | Nearest other human group | Distance to nearest other human group [95% CI] | Matched − nearest other [95% CI] | FDR-adjusted *p* |
|---|---|---|---|---|---|---|
| | Pretrained model | 1.089 [0.907, 1.280] | Wernicke | 2.282 [1.933, 2.688] | −1.193 [−1.614, −0.807] | <0.001 |

**Supplementary Table 7.** Overlap between lesion and recovery masks. Shared coordinates are the intersection of the lesion mask of one syndrome with the recovery mask of the same syndrome (within-syndrome) or of the other syndrome (cross-syndrome). Masks within an architecture have the same size (Qwen, 138,726,604; Phi, 161,061,273; Ministral, 151,309,516 coordinates). The chance expectation is for random masks with the same number of coordinates in each layer-by-projection matrix.

| Architecture | Lesion mask → recovery mask | Shared coordinates | Shared / mask size | Jaccard | Chance expectation |
|---|---|---|---|---|---|
| **Qwen** | Broca → Broca | 59,906,772 | 43.18% | 27.54% | **5.23%** |
| | Wernicke → Wernicke | 58,981,307 | 42.52% | 27.00% | **5.31%** |
| | Broca → Wernicke | **29,912,037** | **21.56%** | **12.08%** | **5.24%** |
| | Wernicke → Broca | **28,610,408** | **20.62%** | **11.50%** | **5.27%** |
| **Phi** | Broca → Broca | 76,126,667 | 47.27% | 30.95% | 5.04% |
| | Wernicke → Wernicke | 74,369,675 | 46.17% | 30.02% | 5.04% |
| | Broca → Wernicke | 51,722,666 | 32.11% | 19.13% | 5.04% |
| | Wernicke → Broca | 46,564,432 | 28.91% | 16.90% | 5.03% |
| **Ministral** | Broca → Broca | 74,790,569 | 49.43% | 32.83% | 5.09% |
| | Wernicke → Wernicke | 74,103,361 | 48.97% | 32.43% | 5.09% |
| | Broca → Wernicke | 52,284,986 | 34.55% | 20.89% | 5.09% |
| | Wernicke → Broca | 49,643,416 | 32.81% | 19.62% | 5.09% |

**Supplementary Table 8.** Centroid-distance comparison between constrained-recovery outputs in Qwen, Phi and Ministral and human language profiles. For each recovery task, adaptation origin and linguistic domain, distance to human control (the prespecified recovery target) was compared with distance to the nearest other human centroid. p is the one-sided bootstrap p value for matched-control distance < nearest-other distance, FDR-adjusted across the 16 comparisons within each architecture. Intervals are 95% percentile confidence intervals from 5,000 bootstrap draws. Qwen and Phi use retained projected samples; Ministral uses all 100 outputs per condition and untrimmed human references.

**Qwen**

| Domain | Model group | Distance to human control [95% CI] | Nearest aphasic human group | Distance to nearest aphasic human group [95% CI] | Control − nearest aphasic group [95% CI] | -adjusted *p* |
|---|---|---|---|---|---|---|
| Fluency | Repetition, Broca-origin | 0.571 [0.463, 0.726] | Wernicke | 1.173 [0.951, 1.438] | −0.602 [−0.806, −0.404] | <0.001 |
| | Repetition, Wernicke-origin | 0.500 [0.427, 0.580] | Wernicke | 1.231 [1.072, 1.419] | −0.731 [−0.916, −0.560] | <0.001 |
| Word retrieval | Repetition, Broca-origin | 0.053 [0.016, 0.099] | Wernicke | 1.032 [0.818, 1.272] | −0.979 [−1.216, −0.766] | <0.001 |

| Domain | Model group | Distance to human control [95% CI] | Nearest aphasic human group | Distance to nearest aphasic human group [95% CI] | Control − nearest aphasic group [95% CI] | -adjusted $p$ |
| --- | --- | --- | --- | --- | --- | --- |
| Morphosyntax | Repetition, Wernicke-origin | 0.138 [0.114, 0.167] | Wernicke | 1.116 [0.897, 1.351] | −0.978 [−1.209, −0.760] | <0.001 |
| | Repetition, Broca-origin | 0.233 [0.153, 0.321] | Wernicke | 0.833 [0.690, 1.005] | −0.601 [−0.808, −0.413] | <0.001 |
| | Repetition, Wernicke-origin | 0.367 [0.325, 0.410] | Wernicke | 1.264 [1.086, 1.473] | −0.897 [−1.108, −0.714] | <0.001 |
| Semantic organization | Repetition, Broca-origin | 0.236 [0.159, 0.315] | Wernicke | 1.446 [1.260, 1.632] | −1.210 [−1.387, −1.026] | <0.001 |
| | Repetition, Wernicke-origin | 0.446 [0.383, 0.517] | Wernicke | 1.508 [1.320, 1.697] | −1.061 [−1.249, −0.865] | <0.001 |
| Fluency | Dialogue, Broca-origin | 0.160 [0.101, 0.228] | Wernicke | 0.948 [0.789, 1.141] | −0.788 [−0.989, −0.618] | <0.001 |
| | Dialogue, Wernicke-origin | 0.078 [0.026, 0.149] | Wernicke | 0.876 [0.717, 1.064] | −0.798 [−0.985, −0.625] | <0.001 |
| Word retrieval | Dialogue, Broca-origin | 0.210 [0.181, 0.241] | Wernicke | 1.189 [0.973, 1.421] | −0.979 [−1.212, −0.764] | <0.001 |
| | Dialogue, Wernicke-origin | 0.178 [0.151, 0.207] | Wernicke | 1.159 [0.940, 1.399] | −0.981 [−1.219, −0.762] | <0.001 |
| Morphosyntax | Dialogue, Broca-origin | 0.237 [0.192, 0.283] | Wernicke | 1.138 [0.965, 1.348] | −0.901 [−1.118, −0.725] | <0.001 |
| | Dialogue, Wernicke-origin | 0.362 [0.314, 0.410] | Wernicke | 1.199 [1.015, 1.417] | −0.837 [−1.058, −0.650] | <0.001 |
| Semantic organization | Dialogue, Broca-origin | 0.155 [0.074, 0.257] | Wernicke | 1.181 [0.993, 1.367] | −1.026 [−1.244, −0.793] | <0.001 |
| | Dialogue, Wernicke-origin | 0.163 [0.096, 0.248] | Wernicke | 1.232 [1.036, 1.425] | −1.070 [−1.279, −0.845] | <0.001 |

**Supplementary Table 8 (continued). Phi**

| Domain | Model group | Distance to human control [95% CI] | Nearest aphasic human group | Distance to nearest aphasic human group [95% CI] | Control − nearest aphasic group [95% CI] | FDR-adjusted $p$ |
| --- | --- | --- | --- | --- | --- | --- |
| Fluency | Repetition, Broca-origin | 1.441 [1.286, 1.605] | Broca | 0.655 [0.404, 0.917] | 0.786 [0.414, 1.160] | 1.000 |
| | Repetition, Wernicke-origin | 1.179 [1.067, 1.292] | Wernicke | 0.965 [0.690, 1.252] | 0.215 [−0.073, 0.486] | 1.000 |
| Word retrieval | Repetition, Broca-origin | 1.998 [1.768, 2.237] | Broca | 0.141 [0.037, 0.521] | 1.857 [1.299, 2.102] | 1.000 |
| | Repetition, Wernicke-origin | 1.080 [0.921, 1.254] | Wernicke | 0.143 [0.046, 0.397] | 0.938 [0.706, 1.046] | 1.000 |
| Morphosyntax | Repetition, Broca-origin | 0.444 [0.299, 0.653] | Wernicke | 0.495 [0.290, 0.797] | −0.052 [−0.456, 0.326] | 0.572 |

| Domain | Model group | Distance to human control [95% CI] | Nearest aphasic human group | Distance to nearest aphasic human group [95% CI] | Control − nearest aphasic group [95% CI] | FDR-adjusted $p$ |
|---|---|---|---|---|---|---|
| | Repetition, Wernicke-origin | 0.678 [0.573, 0.786] | Wernicke | 1.457 [1.246, 1.698] | −0.778 [−1.006, −0.577] | <0.001 |
| Semantic organization | Repetition, Broca-origin | 1.239 [1.093, 1.397] | Wernicke | 0.668 [0.452, 0.902] | 0.570 [0.310, 0.816] | 1.000 |
| | Repetition, Wernicke-origin | 1.125 [0.964, 1.284] | Wernicke | 1.405 [1.197, 1.634] | −0.280 [−0.502, −0.078] | 0.005 |
| Fluency | Dialogue, Broca-origin | 0.258 [0.203, 0.320] | Wernicke | 0.556 [0.402, 0.752] | −0.298 [−0.503, −0.121] | <0.001 |
| | Dialogue, Wernicke-origin | 0.191 [0.127, 0.263] | Wernicke | 0.671 [0.489, 0.898] | −0.480 [−0.718, −0.277] | <0.001 |
| Word retrieval | Dialogue, Broca-origin | 0.198 [0.156, 0.243] | Wernicke | 0.829 [0.611, 1.077] | −0.631 [−0.887, −0.404] | <0.001 |
| | Dialogue, Wernicke-origin | 0.372 [0.315, 0.435] | Wernicke | 0.648 [0.423, 0.888] | −0.276 [−0.536, −0.028] | 0.022 |
| Morphosyntax | Dialogue, Broca-origin | 0.391 [0.344, 0.437] | Wernicke | 1.160 [0.966, 1.392] | −0.769 [−0.997, −0.575] | <0.001 |
| | Dialogue, Wernicke-origin | 0.632 [0.591, 0.674] | Wernicke | 1.393 [1.189, 1.628] | −0.761 [−0.997, −0.561] | <0.001 |
| Semantic organization | Dialogue, Broca-origin | 0.373 [0.312, 0.443] | Wernicke | 0.865 [0.679, 1.048] | −0.492 [−0.699, −0.276] | <0.001 |
| | Dialogue, Wernicke-origin | 0.421 [0.352, 0.495] | Wernicke | 0.820 [0.634, 1.012] | −0.399 [−0.616, −0.178] | <0.001 |

**Supplementary Table 8 (continued). Ministral**

| Domain | Model group | Distance to human control [95% CI] | Nearest aphasic human group | Distance to nearest aphasic human group [95% CI] | Control − nearest aphasic group [95% CI] | FDR-adjusted $p$ |
|---|---|---|---|---|---|---|
| Fluency | Repetition, Broca-origin | 4.798 [3.642, 6.079] | Wernicke | 5.615 [4.437, 6.911] | −0.818 [−1.019, −0.614] | <0.001 |
| | Repetition, Wernicke-origin | 5.044 [3.794, 6.359] | Wernicke | 5.872 [4.627, 7.215] | −0.828 [−1.034, −0.622] | <0.001 |
| Word retrieval | Repetition, Broca-origin | 3.848 [3.069, 4.711] | Broca | 1.823 [1.007, 2.752] | 2.025 [1.724, 2.339] | 1.000 |
| | Repetition, Wernicke-origin | 3.665 [2.592, 4.878] | Broca | 1.646 [0.542, 2.892] | 2.019 [1.730, 2.316] | 1.000 |
| Morphosyntax | Repetition, Broca-origin | 2.499 [2.203, 2.814] | Broca | 0.467 [0.206, 0.885] | 2.032 [1.398, 2.511] | 1.000 |
| | Repetition, Wernicke-origin | 0.883 [0.724, 1.074] | Wernicke | 0.086 [0.039, 0.466] | 0.797 [0.338, 0.936] | 1.000 |
| Semantic organization | Repetition, Broca-origin | 2.743 [2.460, 3.035] | Broca | 0.692 [0.429, 1.009] | 2.051 [1.810, 2.247] | 1.000 |

| Domain | Model group | Distance to human control [95% CI] | Nearest aphasic human group | Distance to nearest aphasic human group [95% CI] | Control − nearest aphasic group [95% CI] | FDR-adjusted $p$ |
|---|---|---|---|---|---|---|
| Fluency | Repetition, Wernicke-origin | 2.170 [1.923, 2.448] | Broca | 0.666 [0.404, 1.020] | 1.504 [0.980, 1.928] | 1.000 |
| | Dialogue, Broca-origin | 0.291 [0.232, 0.360] | Wernicke | 0.541 [0.376, 0.770] | −0.251 [−0.486, −0.063] | 0.015 |
| | Dialogue, Wernicke-origin | 1.688 [1.020, 2.415] | Wernicke | 2.517 [1.847, 3.283] | −0.830 [−1.033, −0.633] | <0.001 |
| Word retrieval | Dialogue, Broca-origin | 0.160 [0.127, 0.192] | Wernicke | 1.168 [0.915, 1.441] | −1.008 [−1.282, −0.754] | <0.001 |
| | Dialogue, Wernicke-origin | 1.162 [0.682, 1.701] | Wernicke | 0.730 [0.437, 1.141] | 0.432 [−0.096, 0.760] | 1.000 |
| Morphosyntax | Dialogue, Broca-origin | 0.233 [0.199, 0.271] | Wernicke | 0.835 [0.618, 1.108] | −0.602 [−0.877, −0.378] | <0.001 |
| | Dialogue, Wernicke-origin | 0.138 [0.058, 0.266] | Wernicke | 0.854 [0.619, 1.131] | −0.716 [−1.025, −0.388] | <0.001 |
| Semantic organization | Dialogue, Broca-origin | 1.913 [1.829, 1.998] | Wernicke | 1.610 [1.408, 1.815] | 0.303 [0.103, 0.498] | 1.000 |
| | Dialogue, Wernicke-origin | 2.272 [2.142, 2.403] | Wernicke | 1.946 [1.699, 2.207] | 0.326 [0.097, 0.551] | 1.000 |